\pdfoutput=1
\documentclass[11pt]{article}

\usepackage[preprint]{acl}

\usepackage{times}
\usepackage{latexsym}
\usepackage[T1]{fontenc}
\usepackage[utf8]{inputenc}
\usepackage{microtype}
\IfFileExists{inconsolata.sty}{\usepackage{inconsolata}}{}

\usepackage{booktabs}
\usepackage{multirow}
\usepackage{amsmath}
\usepackage{graphicx}
\usepackage{adjustbox}   %
\usepackage{xcolor}
\makeatletter\g@addto@macro{\UrlBreaks}{\do\-}\makeatother  %

\title{Can We Trust LLMs for Typological Annotation? \\
A Feature-Level Trust Analysis across Grambank and WALS}

\author{Stergios Chatzikyriakidis \\
  Institute for Language and Speech Processing \\
  Athena Research Center, Athens, Greece \\
  \texttt{s.chatzikyriakidis@athenarc.gr} \\\And
  Socrates Vakirtzian \\
  University of Crete \\
  Department of Philology \\
  \texttt{socratesvak@hotmail.com}}

\begin{document}

\maketitle

\begin{abstract}
Quantitative typology relies on reference databases such as WALS and Grambank, yet the data are far from complete and large parts of both resources remain uncoded. LLMs are an obvious candidate for filling parts of these gaps.  In this paper, we test the ability of LLMs for typological annotation by testing ten LLMs on Grambank ($75$ languages) and WALS ($39$ and $998$ languages), both without context and, where treebanks exist, with evidence retrieved from treebanks and descriptive grammars. Each feature is assessed on its own w.r.t.\ its majority value and a model-free predictor copying values from related languages. Even though the strongest model exceeds $82\%$ accuracy on Grambank, the average across models is ten points or more above the majority value for only $26$ of $195$ features, depending on which language families are sampled. Across $998$ languages, the predictor based on related languages is more accurate than all ten models and beats the best one by six points. In an additional experiment with GPT-6.2 Astra, this flips on WALS ($74.1\%$ against $66.8\%$), whereas on Grambank the model does not improve over GPT-5.4 or related languages. With complete grammars for three languages in the prompt, the models we tested reach $79$--$84\%$ on Grambank and quote their evidence, and we release our per-feature map with family-bootstrap intervals and will release all predictions and table-building scripts to favour the development of methods for careful database curation.
\end{abstract}

\section{Introduction}

Typological databases aim to record the grammatical structure of the world's languages in a single format that allows direct comparison across languages. In particular,  two of the largest resources of this kind, i.e.\ the World Atlas of Language Structures (WALS) \citep{dryer2013wals} and Grambank \citep{skirgard2023grambank}, have been widely used to study linguistic universals, areal patterns and the history of language families. However, given that expert coding from primary grammars requires substantial time and specialist labour, most cells in WALS are empty, Grambank still leaves many cells uncoded, and neither database covers half of the world's languages.

Recent LLMs display substantial linguistic and metalinguistic knowledge (Section~\ref{sec:metaling}). What can they offer here? Suppose we give a ready-made model a language name and a feature description: on WALS-style questions, \citet{arcon2026} find that strong models still fail to beat each feature's majority value, and there is a danger in these cases that might escape the usual performance summary from one global accuracy score, since most typological features are heavily skewed toward one class and related languages share much of their grammatical structure (so copying values from coded relatives sets a high bar), so a human coder has to check feature by feature whether a model adds anything to those two model-free predictions.

In this paper, we attempt to take an initial step in this direction by scoring LLMs feature by feature against both baselines. Specifically, our contributions are the following:
\begin{itemize}
\item We evaluate ten LLMs on three evaluation sets: Grambank-75 (mostly binary features, $75$ languages), WALS-75 (multi-valued features, $39$ treebank languages) and WALS-998 ($998$ languages), testing each model both without context and, on the first two sets, across three retrieval setups using Universal Dependencies treebanks \citep{demarneffe2021ud,ud214} and descriptive grammars \citep{virk2020dream}, alongside whole-grammar runs of six models on three languages.
\item Feature-level margins anchor our analysis. Specifically, our per-feature map can be used to assess the extent to which a specific feature improves over its majority value with family-bootstrap intervals and class-sensitive scores, so predictions can be kept or passed to human coders per feature.
\item Across all three sets we compare against a model-free genealogical predictor that beats every one of the ten models at the $998$-language scale, and we test that result on a model released after the main study.
\item We will make our code and data available in order to promote the reproducible curation of typological tables, releasing every prediction, the gold data and the scripts that rebuild our tables.
\end{itemize}

\section{Related Research}
\label{sec:related}

\subsection{Typological Databases and Feature Prediction}
\label{sec:databases}

Systematic cross-linguistic generalisation builds on the typological tradition of \citet{greenberg1963}, \citet{comrie1989} and \citet{croft2003}. Out of that tradition grew several reference databases, including WALS \citep{dryer2013wals}, Grambank \citep{skirgard2023grambank}, Glottolog \citep{hammarstrom2023glottolog} and PHOIBLE \citep{moran2019phoible}. Both WALS and Grambank record hundreds of structural features across thousands of languages, and we use the two of them as our gold standards here.

Missing entries in these databases have also been approached as statistical prediction targets. \citet{daume2009} model areal and genealogical structure in WALS jointly in a Bayesian hierarchy, while \citet{bjerva2019} use matrix factorisation over co-varying features, and SIGTYP 2020 cast WALS completion as a shared held-out benchmark \citep{bjerva2020sigtyp}, whose submissions include systems that combine language embeddings with conditional probabilities \citep{vastl2020}. Closest to us in this line, \citet{hus2026} use retrieval-augmented generation over descriptive grammars to complete Grambank for five typologically diverse low-resource languages. Concurrently, \citet{yang2026agents} code Grambank features for $25$ languages with an LLM agent that reads reference grammars. Neither study checks its models against related languages, even if the notion of completion assumed in these benchmarks is the same or similar, while a parallel strand induces typological properties from raw corpora \citep{ostling2015,asgari2017} for downstream multilingual and low-resource NLP \citep{ponti2019}.

\subsection{Metalinguistic Competence of LLMs}
\label{sec:metaling}

As regards LLMs, a distinct research question concerns what explicit knowledge they have \emph{about} language, apart from using it fluently. \citet{mahowald2023} argue that formal linguistic competence and functional reasoning are distinct and should be evaluated separately. \citet{begus2023} show that GPT-4 can produce consistent formal analyses in syntax, phonology and semantics. Other work probes model internals rather than outputs \citep{chi2020,waldis2024holmes}. Especially close to our setup is the study of \citet{arcon2026}, who prompt models directly for metalinguistic \emph{knowledge} on WALS features phrased as multiple-choice questions over the coded languages in the database. In their experiments, GPT-4o gets the highest score at $0.367$ accuracy, and although all models outperform random guessing, none of them gets past the majority-class baseline, a comparison we scale up here across Grambank and WALS, ten models and three retrieval conditions against both majority values and related languages.

\subsection{Retrieval-Augmented Generation}
\label{sec:rag}

Retrieval-Augmented Generation (RAG) relies on systems that leverage some external source to reduce parametric gaps in pre-trained models at inference time \citep{lewis2020rag,guu2020realm,borgeaud2021retro,izacard2022atlas,shi2023replug}. Grammars exist for many low-resource languages. Earlier studies extracted typological cues from them via binary term spotting \citep{hammarstrom2021termspotting}, neural extraction \citep{sprakbanken2021} and 248-language RAG over WALS and Grambank in \citet{kornilov2024mtob}, yet whether current state-of-the-art neural network models gain enough per feature from retrieval for coders to accept values unchecked remains open.

\section{Experimental Setup}
\label{sec:setup}

\subsection{Tasks and gold standards}

In this section we describe the experimental setup across our two typological databases, each formulated as a held-out prediction task.

\paragraph{Grambank.} For a given (language, feature) pair, the task is to predict the Grambank value. There is either a binary or a multi-valued classification of each feature: $1$ (present) vs.\ $0$ (absent) on most features, and three or four values on six word-order features (for example, \emph{``Does Modern Greek have definite articles?''} $\rightarrow 1$). We take the 75 languages that have both a Universal Dependencies treebank and a Grambank entry across 195 features. In total, there are $12{,}855$ coded gold cells (language--feature pairs with a Grambank value) for every model and context setting.

\paragraph{WALS.} For a (language, feature) pair in WALS, a model has to select the gold category out of $2$ to $28$ possible options. Random guessing averages just $23.3\%$ across features. We use two splits, and it is important to consider the factors that might contribute to the different coverage of each split: in \textbf{WALS-75}, starting from the 75 UD treebank languages of Grambank-75 leaves $39$ languages with adequate WALS coding across $180$ multi-valued features ($4{,}477$ gold cells, keeping the label WALS-75 for the 75-language pool). In \textbf{WALS-998}, we include $998$ languages from $170$ families, with roughly $60$ out of $190$ features coded per language on average ($59{,}887$ gold cells per model), run without retrieval to test pre-training knowledge alone.

\subsection{Models}

We evaluate ten LLMs from proprietary and open-weight families, with a wide range of sizes and reasoning styles: \textbf{GPT-5.4} \citep{openai2025gpt5}, \textbf{GPT-4o} \citep{openai2024gpt4o}, \textbf{GPT-5.4-nano} \citep{openai2025gpt5}, \textbf{DeepSeek-V3.2} and \textbf{DeepSeek-V4-Pro} \citep{deepseekai2024deepseekv3}, \textbf{Mistral-Large-3.2} \citep{mistral2024large}, \textbf{Llama-3.3-70B-Instruct} \citep{grattafiori2024llama}, \textbf{Phi-4} \citep{abdin2024phi4}, and both the non-reasoning and reasoning variants of \textbf{Grok-4} \citep{xai2025grok4}. Prompts are identical across models. In specific, we present an extensive series of controlled experiments where pre-trained language models receive the exact same feature definitions and output schemas in a single zero-shot call, while \textbf{GPT-6.2 Astra} \citep{microsoft2026gpt62} (released in November 2026) was tested afterwards and is reported separately in Section~\ref{sec:astra} outside the pooled scores (see Appendix~\ref{app:models} for decoding settings, sizes, access modes and run counts). For the whole-grammar condition as this is described in Section~\ref{sec:wholebook}, we also used Claude Opus 5.5 \citep{anthropic2026opus55} and Claude Fable 5.2 \citep{anthropic2026fable52}, together with GPT-5.4, GPT-5.4-nano, GPT-6.2 Astra and Grok-4.

\subsection{Context conditions}
\label{sec:conditions}

Besides the no-context run, three retrieval conditions are used:
\begin{itemize}
\item \textbf{NoRAG (parametric).} Each call supplies the language name, the family and the feature question alone, with no external text, so pre-training knowledge is isolated.
\item \textbf{Stats-RAG.} More than $100$ summary statistics are computed from UD treebanks (up to $8{,}000$ sentences per language), i.e. constituent-order counts, adjective--noun and other modifier orders, adposition placement, case and agreement rates, article frequencies, negation placement and pro-drop rates, and where applicable to a feature these numbers are injected into the prompt as counts and percentages (structured numerical retrieval).
\item \textbf{Sent-RAG.} Feature-specific matchers retrieve the three most relevant UD sentences, with full annotations for each token (form, UPOS, morphological features, dependency relations). Matchers exist for $105$ of the $195$ Grambank features, while on the remaining features the prompt states explicitly that no treebank evidence is available (textual retrieval of \emph{annotated examples}).
\item \textbf{Grammar-RAG.} Using multilingual BM25 queries over the DReaM digitised grammar collection (and April 2026 English Wikipedia articles \citep{wikipedia2026} whenever DReaM text for a language is brief), up to three prose passages are fetched per feature, though roughly $30$ distinct passages per language serve all $195$ features. Although retrieval results show some differences due to the nature of the corpora, on Grambank-75 $18\%$ of cells receive no passage and an explicit no-description notice (all features in four languages), $24\%$ receive library metadata, OCR errors or non-English text, and $58\%$ receive clean prose largely from Wikipedia, which we break down in Section~\ref{sec:rag-effect}.\footnote{A pilot index that also included WALS website chapters (the gold source for WALS) was discarded on both databases.}
\end{itemize}

Grambank-75 covers all four conditions, WALS-75 the NoRAG, Stats-RAG and Sent-RAG conditions, whereas WALS-998 is evaluated in the NoRAG condition only, as it was impossible to get the necessary resources for all the 998 languages. Grammar-RAG runs were also made on WALS-75, but the passages sent in these runs were not saved, so we cannot check whether they contained WALS text, and we leave them out. In a later time, we rebuilt a clean grammar-only index (Grammar-RAG-v3) for the $17$ Grambank-75 languages ($9$ in WALS-75) with a usable grammar of the language, where Wikipedia, DReaM and the WALS website were excluded and every passage mentioning WALS or Grambank was removed (Appendix~\ref{app:rag}).

\subsection{Baselines}
\label{sec:baselines}

 The \textbf{random} baseline scores $50\%$ on binary Grambank features ($49.4\%$ over all cells, given the six word-order features with three or four values) and $1/k$ on $k$-option WALS features ($23.3\%$ mean across features), while our \textbf{rule-based} threshold predictor over Stats-RAG counts (e.g.\ predicting GB020 $= 1$ when definite articles exceed $5\%$ of determiner tokens) covers $46\%$ of Grambank cells at $57.5\%$ accuracy and abstains elsewhere, since fixed rules require explicit treebank thresholds that do not apply to every feature.

Class skew requires a more strict baseline. In order to illustrate the data imbalance in the classification, note that $68$ of $195$ Grambank features share one value in $\geq 85\%$ of our 75 languages: predicting each feature's majority value (the \textbf{majority-class baseline}, whose share is the feature's \emph{base rate}) already reaches $76.4\%$ on Grambank-75 cells, $66.4\%$ on WALS-75 cells and $55.2\%$ on WALS-998 cells against $\approx 23\%$ random floors ($68.1\%$ and $54.4\%$ on WALS when features are weighted equally as in our map, vs.\ $76.4\%$ both ways on Grambank-75), and any model has to clear this bar to show feature knowledge.

Related languages set the strongest model-free bar. Our leave-one-out \textbf{genealogical} predictor uses no parameters or similarity scores, taking the majority value in the target language's genus (with fallback to family, macroarea and global majority, using Glottolog \citep{hammarstrom2023glottolog} on Grambank-75 and WALS genealogy on WALS-75 and WALS-998) to reach $80.8\%$ on Grambank-75, $68.1\%$ on WALS-75 and $66.8\%$ on WALS-998, ahead of leave-one-out global majorities ($75.3\%$, $64.3\%$ and $54.5\%$). Five-nearest-neighbour imputation over other gold Grambank values reaches $81.6\%$ on Grambank-75 (reported for reference only, as feature-based approaches still give better results when reading other entries of the database being completed).

\subsection{Per-feature scoring}
\label{sec:trustmetric}

For each feature, we average accuracy over answered cells across all runs of the ten primary models in the main setups ($40$ runs on Grambank-75, $30$ on WALS-75 and ten NoRAG runs on WALS-998, with response coverage in Appendix~\ref{app:extra} and single-best/oracle ceilings in Appendix~\ref{sec:oracle}), which gives \emph{pooled accuracy} without selecting the best condition per feature on test data, a step we consider highly important for estimating the quality of existing predictions and interpreting model results accordingly. A constant ``absent'' guess already gets $95\%$ on any feature absent in $95\%$ of languages, so our primary score is the \emph{margin} (pooled accuracy minus base rate, in percentage points): we elected to group those categories in our summaries, because the classification between \textbf{high} ($\geq 10$ points), \textbf{moderate} ($3$--$10$) and \textbf{none} ($<3$) separates genuine gains over the modal class from raw-accuracy tiers of high ($\geq 85\%$), medium ($65$--$85\%$) and low ($<65\%$), with full unbanded scores in Appendix~\ref{app:trustmap}. In addition, $95\%$ confidence intervals are calculated over $2{,}000$ whole-family bootstrap resamples ($21$ families on Grambank-75, $11$ on WALS-75 and $170$ on WALS-998, where we recompute pooled accuracy and base rate in each resample), and per-feature balanced accuracy (mean recall per class) together with macro-F1 over gold classes check minority detection when simple heuristics do not suffice to recover rare feature values.

\section{Results}
\label{sec:results}

\subsection{How accurate are the models?}
\label{sec:overall}

Accuracy across all ten models and retrieval setups on Grambank-75 is reported in Table~\ref{tab:gb-matrix}. Grok-4 (reasoning) and GPT-5.4 under Grammar-RAG top the table at $82.5\%$ and $82.2\%$, whereas GPT-5.4-nano under NoRAG scores $67.7\%$. Context shifts are mostly minor. Six models stay within two points of NoRAG in every setup (and GPT-4o and Phi-4 within $2.1$), apart from GPT-5.4-nano gaining $5.2$ points with Stats-RAG and Grok-4 (non-reasoning) losing $3.5$ with Grammar-RAG (Section~\ref{sec:rag-effect}), whereas on the harder multi-valued WALS tasks (Table~\ref{tab:wals-matrix}) Grok-4 (reasoning) under NoRAG leads WALS-75 at $78.8\%$ vs.\ $42.6\%$--$68.8\%$ for the other nine models and WALS-998 spans $39.9\%$ to $60.8\%$ (all scored over answered cells, where coverage in Appendix~\ref{app:extra} is near-complete except Grok-4 non-reasoning leaving $6$--$11\%$ of WALS-75 cells blank and Llama-3.3-70B and GPT-4o answering $90$--$94\%$ of Grambank cells in some RAG runs).

\begin{table}[t]
\centering\small
\setlength{\tabcolsep}{5pt}
\def\gbbaselines{\textit{Majority value: 76.4 \quad Genealogical: 80.8 \quad Random: 49.4}}
\ifdefined\gbmatrixwidth\else\newlength{\gbmatrixwidth}\fi
\settowidth{\gbmatrixwidth}{\gbbaselines}\addtolength{\gbmatrixwidth}{2\tabcolsep}
\begin{adjustbox}{max width=\columnwidth}
\begin{tabular*}{\gbmatrixwidth}{@{\hspace{\tabcolsep}\extracolsep{\fill}}lrrrr}
\toprule
Model & NoRAG & Stats & Sent & Gram \\
\midrule
GPT-5.4 & 81.8 & 80.8 & 82.1 & \textbf{82.2} \\
Grok-4 (reasoning) & 80.9 & 80.6 & 82.2 & \textbf{82.5} \\
Grok-4 (non-reas.) & 79.1 & 78.8 & \textbf{79.3} & 75.6 \\
DeepSeek-V4-Pro & 77.7 & 78.4 & \textbf{79.6} & 78.6 \\
DeepSeek-V3.2 & 77.8 & 78.1 & \textbf{79.6} & 78.9 \\
Mistral-Large-3.2 & 77.5 & 78.2 & 78.9 & \textbf{79.1} \\
GPT-4o & \textbf{79.9} & 78.5 & 79.4 & 77.8 \\
Llama-3.3-70B & 74.0 & \textbf{74.9} & 74.1 & 74.4 \\
Phi-4 & 71.8 & \textbf{73.9} & 73.4 & 73.2 \\
GPT-5.4-nano & 67.7 & \textbf{72.9} & 71.0 & 71.8 \\
\midrule
Column mean & 76.8 & 77.5 & 78.0 & 77.4 \\
\midrule
\multicolumn{5}{l}{\makebox[0pt][l]{\gbbaselines}} \\
\bottomrule
\end{tabular*}
\end{adjustbox}
\caption{Accuracy (\%) on \textbf{Grambank-75} ($12{,}855$ cells) for each model and
context condition, over the cells each run answered. Best condition per model in
bold. Models are ordered by size, largest first; the proprietary models' sizes are
undisclosed, so their placement reflects model class. The last row is the mean over
the ten models. The three baselines are described in Section~\ref{sec:baselines}; the
rule-based baseline answers $46\%$ of the cells and is correct on $57.5\%$ of those.}
\label{tab:gb-matrix}
\end{table}

\begin{table}[t]
\centering\footnotesize
\setlength{\tabcolsep}{3.5pt}
\begin{adjustbox}{max width=\columnwidth}
\begin{tabular}{lrrrr}
\toprule
& \multicolumn{3}{c}{WALS-75 (39 lang.)} & WALS-998 \\
\cmidrule(lr){2-4}\cmidrule(lr){5-5}
Model & NoRAG & Stats & Sent & NoRAG \\
\midrule
GPT-5.4 & 68.7 & \textbf{68.8} & 68.1 & 58.2 \\
Grok-4 (reasoning) & \textbf{78.8} & 74.6 & 78.2 & 60.8 \\
Grok-4 (non-reas.) & 60.4 & \textbf{62.2} & 62.0 & 50.9 \\
DeepSeek-V4-Pro & 62.4 & 62.7 & \textbf{63.0} & 52.5 \\
DeepSeek-V3.2 & 60.1 & 59.8 & \textbf{60.6} & 48.6 \\
Mistral-Large-3.2 & 56.3 & \textbf{57.0} & 55.5 & 47.2 \\
GPT-4o & 63.8 & \textbf{64.4} & 64.0 & 51.2 \\
Llama-3.3-70B & \textbf{51.9} & 51.2 & 51.8 & 42.1 \\
Phi-4 & \textbf{50.9} & 49.7 & 50.9 & 42.5 \\
GPT-5.4-nano & 42.6 & \textbf{45.1} & 44.0 & 39.9 \\
\midrule
Column mean & 59.6 & 59.5 & 59.8 & 49.4 \\
\bottomrule
\end{tabular}
\end{adjustbox}
\caption{Accuracy (\%) on \textbf{WALS}, over the cells each run answered. Left: WALS-75
($180$ multi-valued features, $39$ languages, $4{,}477$ cells) in three context
conditions; best condition per model in bold. Right: WALS-998
($998$ languages, $59{,}887$ cells), NoRAG only. The last row is the mean over the
models in each column. Baselines (Section~\ref{sec:baselines}): majority value $66.4$
on WALS-75 and $55.2$ on WALS-998; genealogical predictor $68.1$ and $66.8$; random
$23.3$ on both, averaged over features.}
\label{tab:wals-matrix}
\end{table}

\subsection{Where does the accuracy come from?}
\label{sec:trustmap}

In Table~\ref{tab:where} we break down these aggregate scores across bands (see Appendix~\ref{app:trustmap} for the full per-feature table).

\paragraph{Base rate and margin.} Across the $195$ features of Grambank-75, pooled model accuracy closely follows each feature's base rate ($r = 0.68$, averaging $77.1\%$ against a $76.4\%$ mean base rate for a $+0.7$-point mean margin), which indicates that raw performance is mainly explained by the contribution of each individual feature's majority class: although $59$ features reach at least $85\%$ raw accuracy, $50$ of those $59$ already hit $85\%$ under the majority value alone, so margin scoring retains just $5$ of them in the high band while placing $47$ in \emph{none} ($<3$ points), whereas $21$ features underrated by raw accuracy enter the high-margin band (including GB313, GB276 and GB410 from the lowest raw tier), yielding $26$ high-margin features, $38$ moderate ones and $99$ out of $195$ at or below the base rate. High-margin features cluster in surface-visible grammatical domains with $50\%$--$62\%$ base rates: gender and gender agreement (GB051, GB030, GB170, GB171), articles (GB020, GB022), morphological case (GB070, GB072) and verb-final order (GB133).

WALS is harder still. The results show a very significant drop in accuracy relative to the base rate on $123$ of $180$ WALS-75 features (mean margin $-11.0$ points) and $143$ of $190$ WALS-998 features ($-8.8$), even though margin scoring still uncovers $28$ WALS-75 and $16$ WALS-998 features in the high band (vs.\ $20$ and $3$ at $\geq 85\%$ raw accuracy).

\begin{table*}[t]
\centering\small
\setlength{\tabcolsep}{6pt}
\begin{tabular}{lrrr}
\toprule
& Grambank-75 & WALS-75 & WALS-998 \\
\midrule
Features & 195 & 180 & 190 \\
Runs pooled & 40 & 30 & 10 \\
Mean base rate (\%) & 76.4 & 68.1 & 54.4 \\
Pooled accuracy (\%) & 77.1 & 57.1 & 45.6 \\
Mean margin (points) & +0.7 & -11.0 & -8.8 \\
Features at or below base rate & 99 & 123 & 143 \\
\midrule
Raw accuracy: high ($\geq 85$) & 59 & 20 & 3 \\
\quad medium ($65$--$85$) & 97 & 59 & 28 \\
\quad low ($< 65$) & 39 & 101 & 159 \\
Margin: high ($\geq 10$) & 26 & 28 & 16 \\
\quad moderate ($3$--$10$) & 38 & 18 & 17 \\
\quad none ($< 3$) & 131 & 134 & 157 \\
Intervals crossing a band boundary & 125 & 97 & 69 \\
High-margin features with lower bound $\geq 10$ & 0 & 1 & 0 \\
\midrule
Genealogical predictor (\%, over cells) & 80.8 & 68.1 & 66.8 \\
Features where it beats the pooled models by $\geq 3$ & 83 & 103 & 166 \\
Features where the pooled models beat it by $\geq 3$ & 33 & 51 & 6 \\
\midrule
Pooled balanced accuracy & 63.3 & 46.1 & 31.9 \\
Pooled macro-F1 & 60.6 & 39.5 & 25.6 \\
High-margin features with macro-F1 $\geq 70$ & 17 & 4 & 0 \\
\bottomrule
\end{tabular}
\caption{Where the accuracy comes from. All rows are per-feature quantities averaged
or counted over the features of each set, except the genealogical predictor, which is
over cells. Pooled accuracy, margin and class metrics average the runs of the context
conditions run on each set (four on Grambank-75, three on WALS-75, NoRAG only on WALS-998). Intervals are $95\%$ family-block bootstrap
intervals of the margin (Section~\ref{sec:trustmetric}).}
\label{tab:where}
\end{table*}

\paragraph{Sample dependence and prompt variation.} Pooled model accuracy on an individual feature is fairly stable across resamples (e.g.\ $84\%$ to $94\%$ on GB170, the highest-margin feature), whereas the feature's base rate is sensitive to which language families are in the sample. In Grambank-75, Indo-European languages make up $43\%$ of the sample, so family-block resamples that omit Indo-European flip the majority value on features such as sex-based gender (GB051), which is present in $27$ of the $32$ Indo-European languages vs.\ $10$ of the $38$ other coded languages: its $+36.4$-point margin consequently spans $-2.4$ to $+39.3$ in its $95\%$ interval. Across Grambank-75, $125$ of $195$ intervals cross a band cutoff ($3$ or $10$ points). None of the $26$ high-margin features keeps a lower bound of $10$ points, and only four keep a lower bound of at least $3$ points, namely articles (GB020), oblique and core case (GB072, GB070) and verb-final order (GB133). WALS behaves similarly. Due to the limited number of families in WALS-75 (where one family supplies $64\%$ of languages) as well as across WALS-998, $97$ of $180$ and $69$ of $190$ intervals cross a boundary and only feature 51A (case-affix position) keeps a lower bound of $10$, so every band in the map must be read with its interval. We also re-tested the $76$ Grambank-75 features within three points of a cutoff on GPT-5.4 and DeepSeek-V3.2 (two repeats with the original prompt and two repeats across each of two rewordings): identical calls changed $5$--$13$ feature bands and rewordings changed $15$--$30$, whereas overall accuracy moved by less than $0.4$ points except on one rewording that dropped DeepSeek-V3.2 by $2.2$ points (Appendix~\ref{app:robust}).

\paragraph{Comparison with the genealogical baseline.} Related languages explain much of what remains. On Grambank-75, the leave-one-out genealogical predictor gets $80.8\%$ over cells (above the $77.4\%$ model mean and $1.7$ points behind the $82.5\%$ best run, with no run beating it outside zero on paired family-bootstrap intervals in Table~\ref{tab:vs-geneal}, and genealogy leading by $\geq 3$ points on $83$ features vs.\ trailing on $33$), whereas on the $39$ treebank languages of WALS-75 the results show a consistent and substantial performance gap between the best run ($78.8\%$, Grok-4 reasoning, the sole model beating genealogy outside zero in NoRAG, Stats-RAG and Sent-RAG) and the $59.6\%$ model mean around genealogy's $68.1\%$. At the $998$-language scale on WALS-998, genealogy reaches $66.8\%$, six points ahead of the best model ($60.8\%$) and $17$ above the mean ($49.4\%$). All ten model runs sit $6$ to $27$ points below genealogy, which beats the pooled models on $166$ of the $190$ features and trails on just $6$. Even among high-margin features, relatives match or outperform the pooled models on $13$ of $26$ features in Grambank-75 and on $14$ of $16$ in WALS-998. Where a language has no sampled relatives at all, i.e.\ on the $94$ family-isolate languages in WALS-998, the models are at their weakest ($46.0\%$ mean, $53.4\%$ best), whereas genealogy still gets $58.3\%$ via its macroarea majority fallback.

\paragraph{Minority classes and macro-F1.} While accuracy and margin measure gains over a constant predictor, macro-F1 measures how well minority values are identified: pooled macro-F1 is $60.6$ on Grambank-75 (vs.\ $77.1\%$ accuracy), $39.5$ on WALS-75 and $25.6$ on WALS-998 (Table~\ref{tab:where}). Under NoRAG on Grambank-75, Grok-4 (reasoning) is strongest on minority classes, with the highest balanced accuracy ($73.5$) as well as the highest macro-F1 ($70.0$), whereas GPT-5.4 achieves higher raw accuracy at a lower macro-F1 ($65.8$, Table~\ref{tab:class-by-model}). On Grambank-75 the two metrics largely agree, as $17$ of the $26$ high-margin features also reach at least $70$ in pooled macro-F1, whereas on WALS-75 only $4$ out of $28$ high-margin features do.

\subsection{What does retrieval add?}
\label{sec:rag-effect}

Paired accuracy differences relative to NoRAG on jointly answered cells are reported in Table~\ref{tab:paired} (Appendix~\ref{app:rag}). On Grambank-75, most RAG deltas lie between $-1.5$ and $+1.8$ points, with the largest gains on GPT-5.4-nano ($+5.2$ in Stats-RAG, $95\%$ interval $3.0$ to $8.0$, $+3.3$ in Sent-RAG and $+4.1$ in Grammar-RAG, whereas Grammar-RAG drops Grok-4 non-reasoning by $3.6$ and GPT-4o by $2.5$). In fact, certain models seem to be sensitive to changes that should not affect their performance, since on the cells where no passage was retrieved at all (so the model saw no evidence) GPT-5.4-nano gains $+8.9$ points and Grok-4 (non-reasoning) loses $5.8$: on clean prose passages, Grammar-RAG adds $+1.0$ point pooled ($0.2$ to $2.0$) against $-0.8$ on noisy passages (Appendix~\ref{app:rag}), while on WALS-75 Stats-RAG lowers Grok-4 (reasoning) by $4.2$.

Verified grammars isolate the true prose effect (Appendix~\ref{app:rag}). Tested against same-day NoRAG runs in Grammar-RAG-v3, we find that using large pre-trained language models with clean grammar passages improves nine of ten models on the $17$ Grambank languages by $+1.7$ points pooled ($0.6$ to $3.1$), whereas on the $9$ WALS-75 languages the pooled gain is $+1.0$ ($-0.2$ to $2.8$).

\subsection{Does any model dominate?}

No single setup wins every feature. Many factors play a role on the decision of which model to choose, and an oracle picking the best model and condition per feature reaches at least $90\%$ accuracy on $94$ Grambank features vs.\ $60$ for the strongest single run, yet fitting a selector on one subset of language families and applying its choices to held-out families gains at most $0.8$ points across the seven strongest models, so per-feature choices do not transfer across families (Appendix~\ref{sec:oracle}).

\subsection{Are the languages independent?}
\label{sec:dependence}

Sampled languages are phylogenetically coupled rather than independent. For GPT-5.4 on WALS-998, $26\%$ of the between-language variance in accuracy is explained by family membership (bias-corrected $\omega^2$, $p<0.001$), so for estimating mean accuracy its $856$ non-isolate languages correspond to roughly $58$ independent observations ($95\%$ interval $39$--$101$). All ten models display this pattern (Appendix~\ref{app:dependence}), which is why all our confidence intervals resample whole families rather than treating individual languages as independent.

\subsection{Does a newer model change the picture?}
\label{sec:astra}

In November 2026 we evaluated GPT-6.2 Astra without context across all three sets following its release that month (Appendix~\ref{app:astra}). On WALS-998 it achieves $74.1\%$, well ahead of both the best of our ten primary models ($60.8\%$) and the genealogical predictor ($66.8\%$), with a $+7.3$-point lead over genealogy ($6.3$ to $8.3$). On Grambank-75, by contrast, it gets $81.6\%$, on a par with GPT-5.4 ($81.8\%$) and genealogy ($80.8\%$). That improvement is tied to the WALS questions themselves: across $48$ WALS features paired with corresponding Grambank features in the $35$ shared languages, GPT-6.2 Astra leads the ten models by $3.7$ points in the WALS wording and trails the best by $2.6$ points in the Grambank one.

\subsection{What does a whole grammar add?}
\label{sec:wholebook}

Passage retrieval provides only short excerpts, whereas a human coder consults the entire grammar. For Chukchi \citep{dunn1999chukchi}, Apurin\~a \citep{facundes2000apurina} and Welsh \citep{king2015welsh,borsley2007welsh} we put a complete grammar in context, one Grambank feature per call, and asked for the value with a quote and the reasoning (Appendix~\ref{app:wholebook}). Across the $523$ coded cells of those three languages, seven runs from six models score between $79.3$ and $84.1\%$, ahead of the $74.6\%$ genealogical score. Weak models gain the most. Specifically, GPT-6.2 Astra, already at $80.5\%$ without the grammar, gains $+0.6$ points ($-2.7$ to $3.8$) against $+14.7$ for GPT-5.4-nano and $+8.6$ for GPT-5.4, leaving the strongest runs statistically tied, with $86$--$99\%$ of quotes verifiable in the grammar. In the $21$ cells where all runs agree against Grambank, a manual check found Grambank wrong in $15$ and the models wrong in $1$, while $5$ could not be decided from the grammar (Appendix~\ref{app:wholebook}).

\section{Discussion}
\label{sec:discussion}

As regards practical database curation, our experiments point to three main conclusions.

\paragraph{Genealogical baseline.} In our results, the comparison shows that using feature-based classification can still compete with large pre-trained models whenever phylogenetic structure is available: for any target language with coded relatives in the database, copying their majority value requires zero compute, outperforms all ten primary models across WALS-998, and beats the mean model while coming within two points of the top setup on Grambank. Even after GPT-6.2 Astra overtakes genealogy on WALS (showing that rankings shift with newer releases), relatives give a free cross-check: on the $67\%$ of WALS-998 cells where GPT-6.2 Astra and the relatives agree, accuracy is $86\%$, whereas under disagreement the model is right in $51\%$ of cells and the relatives in $28\%$.

\paragraph{Feature selection and human checking.} Model gains are narrow. Specifically, raw accuracy alone leaves open to what extent such results reflect the typological knowledge of the systems, and to what extent they are influenced by other factors such as skewed base rates: LLMs add genuine signal over base rates and genealogy only on binary, roughly balanced ($50\%$--$62\%$), text-visible features such as gender, articles, case and basic constituent order, where a strong model gives a draft worth checking by hand (subject to which families are sampled). Elsewhere human coders remain essential: model outputs barely match the majority value, fall below the macroarea majority on languages without coded relatives, and rarely recover minority values.

\paragraph{Model selection.} One strong model suffices. Although a per-feature oracle beats any individual run by a wide margin, in light of these results, we argue that most of the current per-feature model differences cannot be learned on coded families and transferred to uncoded ones because cross-family selector gains stay at or below $0.8$ points for the stronger models. Running one strong model with clean retrieved evidence where helpful, and filtering its outputs via the per-feature map and intervals, is the practical workflow.

\section{Conclusion}
\label{sec:conclusion}

In this paper, we have evaluated ten LLMs on Grambank and WALS across four context conditions, and scored each feature against its majority value as well as against a genealogical baseline. In particular, the strongest models get $82.5\%$ on Grambank-75, $78.8\%$ on WALS-75 and $60.8\%$ on WALS-998. Yet mean accuracy clears the majority value by $\geq 10$ points on only $26$ of Grambank's $195$ features (depending on sampled families), while copying related languages reaches $80.8\%$ on Grambank-75 and beats all ten models across $998$ languages. GPT-6.2 Astra, which we ran afterwards, gets ahead of genealogy on WALS-998 ($74.1\%$ vs.\ $66.8\%$), but not on Grambank-75. Clean retrieved grammar excerpts added nearly two points on Grambank and showed no clear effect on WALS-75, whereas putting whole grammars in context for three languages yielded larger gains with checkable quotes, and extending the current work to other family-conditioned maps and resource levels \citep{arcon2026} is a natural next step for future research.

\section*{Limitations}

We also note a number of limitations of the evaluation setup, as well as our current models and reference databases. Both gold standards are incomplete and in places contested, since Grambank and WALS were coded by separate teams under distinct definitions where some ``errors'' reflect defensible alternative analyses. Moreover, treebank retrieval requires UD (leaving WALS-998 without retrieval and preventing direct extrapolation to treebank-less languages), Grambank-75 Grammar-RAG had $18\%$ empty cells, $24\%$ noisy/non-English passages and weak feature specificity, WALS-75 Grammar-RAG runs were left out because their passages were not saved, Grammar-RAG-v3 covered just $17$ languages across five mostly Indo-European families, and whole-grammar runs covered Grambank alone on three languages (two runs with shortened grammars, and discrepant consensus cells still under check and counted as errors).

Scoring and API execution impose further limits. Map scores are global and per feature rather than per cell. Even a high-margin feature can be mispredicted on a specific language, and with only $11$ families in WALS-75 ($64\%$ of languages in one family) and $21$ in Grambank-75, it is wise to seriously consider sampling issues and to discuss the limitations of evaluation under approximate, likely slightly narrow family-bootstrap intervals. Every main prediction is a single zero-shot completion from one prompt at temperature $0.1$: two rewordings and a repeat call on two models across the $76$ near-boundary Grambank-75 features barely change overall accuracy yet shift up to $30$ feature bands (Appendix~\ref{app:robust}, untested on WALS), vendor APIs prevent bit-exact replay without local open-weight serving under pinned deterministic software, our per-cell logs freeze a dated snapshot, and four Grambank runs took place six months later (Appendix~\ref{app:models}).

Contamination is an open concern. GPT-6.2 Astra was evaluated once, months later, at temperature $1$ with a larger output cap (Appendix~\ref{app:astra}), and its WALS-only jump may reflect recall of long-public WALS tables. More broadly, WALS, Grambank, Wikipedia and many grammars are public online and probably in pre-training corpora, where even without naming WALS, Grambank or their editors on Grambank-75, April 2026 Wikipedia passages can restate database-derived values, and margin scoring corrects for class skew rather than memorisation, so a big question with respect to these systems is their ability to generalize beyond recall of public tables.

\section*{Ethical Considerations}

In comparative and historical linguistics, a well-known problem of NLP evaluation benchmarks is that imputed errors do not stay confined to a leaderboard, because downstream descriptive and phylogenetic studies treat typological databases directly as reference data, with error rates sharpest on family isolates lacking coded relatives (Section~\ref{sec:trustmap}) where human coders also have no related language for cross-checking. We take these results to provide direct evidence against any analysis that imposes uncritical model completion in place of human coders: on most features models fail to beat the majority value, and displacing primary descriptive labour harms the specialist community on which these databases depend, so our map is meant to focus human effort rather than replace it. At the same time, our main study scored roughly $1.24$ million predictions plus $0.22$ million in November ($30\%$ of the main study from the three open models above $600$B parameters), so approaches that achieve good performance with fewer resources should be prioritized over querying large models on features where they fail to clear the majority baseline.
\bibliography{references}

\appendix

\clearpage
\section{Language Dependence: Full Analysis}

\label{app:dependence}

\noindent In this appendix we present the full analysis behind Section~\ref{sec:dependence}, i.e.\ whether the accuracy of a model on one language is independent of its accuracy on related languages. Unless noted otherwise, the unit of analysis is the individual language, and we measure per-language accuracy for GPT-5.4 on WALS-998 under NoRAG as the share of coded features answered right among the languages in the database for which a value is provided with respect to each answered feature. Families, genera and macroareas follow the WALS genealogy.

\begin{figure}[t]
	\centering
	\includegraphics[width=\columnwidth]{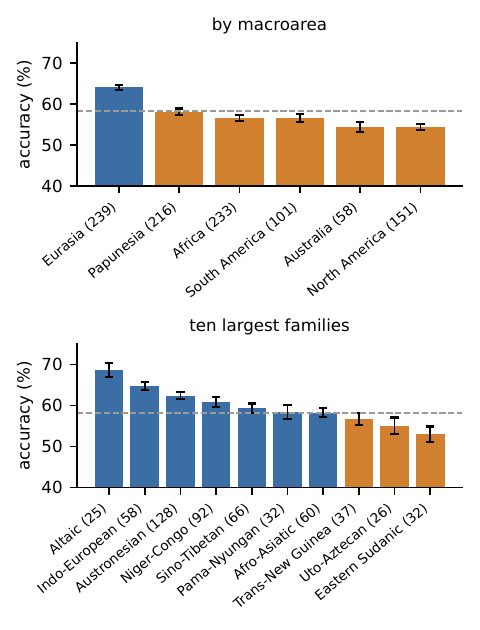}
	\caption{Mean per-language accuracy on WALS-998 (GPT-5.4) by macroarea
(top) and by the ten largest families (bottom). Error bars are $\pm 1$ standard
error with languages treated as independent, which understates the uncertainty
of the macroarea means. The dashed line is the overall mean ($58.2\%$). Bars are
blue above and orange below it. The number of languages is in parentheses.}
\label{fig:depend}
\end{figure}

\paragraph{Between-family variance.}
Specifically, the results show a consistent and substantial performance gap between different lineages: when the $998$ languages are grouped by family, we get $38\%$ of the between-language variance sitting between families ($\eta^{2}$, permutation $p<0.001$), even though $\eta^{2}$ is pushed upward by the $94$ single-language families out of $170$ whose whole deviation from the mean counts toward between-family variance. With bias correction ($\omega^{2}$) we get $26\%$, and we get the exact same $26\%$ value if we keep only the $856$ languages belonging to families with three or more coded members. Figure~\ref{fig:depend} shows that language families display no uniformity with respect to mean accuracy: across the ten largest families, mean scores run from $53\%$ (Eastern Sudanic) up to $69\%$ (Altaic).

\paragraph{Macroarea and geographic neighbours.}
If the $998$ languages are grouped by macroarea instead, macroarea accounts for $10\%$ of the variance. On the other hand, the data are far from clear-cut because $165$ of the $170$ families fall inside a single macroarea, so knowing a language's family almost always fixes its macroarea, and once family enters first, macroarea adds just $0.5\%$ in $\eta^{2}$ (below $0.2\%$ after bias correction) whereas family still adds $16\%$ above macroarea after bias correction ($28\%$ in $\eta^{2}$). In order to investigate the effect of local areal proximity at a finer scale, we took each language's eight nearest geographic neighbours from other families: if geography mattered beyond family, languages where the model beats its family mean would sit near unrelated languages that also beat theirs. We see no such relation: after subtracting family means, per-language accuracy is uncorrelated with unrelated neighbours (Moran's $I=-0.02$, where $0$ denotes no spatial relation, permutation $p=0.90$), and adding the mean accuracy of those eight neighbours to the family model accounts for zero extra variance. Consequently, macroarea gaps mostly reflect which families live in each macroarea, and we take these results to provide direct evidence against treating geography rather than genealogy as the main driver here.

\paragraph{Effective sample size.}
Intraclass correlation (ICC) quantifies how much closer two languages from the same family sit in accuracy than two languages sampled at random. Over the $52$ families with three or more coded languages ($856$ languages), the one-way ANOVA ICC is $0.27$, and it stays between $0.22$ and $0.28$ as the minimum family size varies from two to ten. Within-family clustering lowers the effective information in the dataset, where the design effect gives the factor by which clustering inflates the variance of the sample mean. Unequal family sizes matter here. Austronesian alone supplies $128$ of the $856$ languages against many three- or four-language families, so it is important to consider the factors that might contribute to cluster weighting and compute the design effect from the size-weighted mean family size rather than the simple mean. That calculation yields a design effect near $15$. For estimating overall mean accuracy, those $856$ languages carry roughly the weight of $58$ independent observations ($95\%$ family-bootstrap interval $39$--$101$), close to the family count itself, whereas an unweighted mean family size would suggest an overly optimistic $165$.

\paragraph{Robustness.}
We observe that the model's output is robust to variations in its variance estimator, checkpoint choice and feature mix. Specifically, a REML fit of the same specification yields a higher ICC ($0.35$, roughly $46$ effective observations), which makes our ANOVA estimate the conservative choice. Across all ten primary models on per-language accuracy, we get the very same pattern (ICC $0.19$--$0.35$, and at most $79$ effective observations). On the strongest checkpoint, Grok-4 (reasoning), family membership accounts for $35\%$ of variance ($\omega^{2}$) with an ICC of $0.33$ and roughly $49$ effective observations. At the same time, different languages are coded for different subsets of features, and features differ in difficulty. To control for feature difficulty, we subtracted from each prediction the model's mean accuracy on that feature across all other languages and averaged those residuals per language, which still gives an ICC of $0.30$. Typological typicality does not explain the clustering either: after we score each language's typicality as the share of its coded features carrying the global modal value and remove the accuracy predicted by typicality, the residual ICC is still $0.27$.

\paragraph{Consequences for the per-feature map.}
Related languages move together in accuracy, so our per-feature margins and bands rest on correlated observations whose true uncertainty is far wider than naive standard errors suggest. In that respect, this finding suggests caution in interpreting leaderboard results and in the conclusions that one draws from the $998$-language figure. That count measures lineage coverage rather than $998$ independent trials, which is why Section~\ref{sec:trustmetric} resamples whole families.

\paragraph{Family-conditioned pooling.}
Genealogical coupling can also help database completion. An ICC of $0.27$ indicates that model reliability varies partly by lineage and could in principle be estimated per family, while related languages share grammatical values so missing cells can often be copied from coded relatives, as in genealogically structured typological models \citep{daume2009,bjerva2019}. In fact, feature-based classification methods can compete with the pre-trained language models whenever family structure is strong: copying the modal value of a language's coded relatives reaches $80.8\%$ on Grambank-75 (above the $77.4\%$ model average) and $66.8\%$ on WALS-998, six points ahead of the best model (Section~\ref{sec:trustmap}), which points toward a family-conditioned reliability map.

Data sparsity prevents estimating such a map cell by cell. In specific, a separate estimate for each of the $32{,}300$ (feature, family) pairs can only draw on languages in that family coded for that feature, yet a further limitation of our work concerns the nature and type of data available across families: $94$ of the $170$ families have just one language, and the median language is coded for only $45$ of the $190$ features. In our matrix, $46\%$ of all (feature, family) pairs have zero coded languages and the median non-empty pair has just one, whereas a $\pm 3.5$-point interval inside the $7$-point moderate band ($3$--$10$ points) demands roughly $800$ languages near $50\%$ accuracy. Even the largest WALS-998 pair holds only $128$ languages (and just $20$ pairs exceed $100$), so due to the limited number of coded languages per cell we can rule out any unpooled estimate per pair.

For this reason, our global map can be used as a first basis to create more fine-grained maps through partial pooling, i.e.\ a feature effect plus a family random effect (ideally fitted over the Glottolog tree) where sparse families shrink back toward the global map while well-sampled families depart from it whenever coded relatives support a shift, so accuracy should stay at least on a par with our global map while improving in dense families (where within-family transfer is safer than the cross-family transfer that limits Appendix~\ref{sec:oracle}).

\section{The Feature-Level Trust Map}
\label{app:trustmap}

Tables~\ref{tab:trustmap-grambank}, \ref{tab:trustmap-wals75} and~\ref{tab:trustmap-wals998} present the per-feature map of Section~\ref{sec:trustmap} in full for Grambank-75, WALS-75 and WALS-998 respectively. Here, every feature of every set is given with a) its majority-class base rate, b) pooled model accuracy, c) the margin between them and its family-bootstrap interval, d) the accuracy of the genealogical predictor, e) pooled macro-F1, and f) its band under both scorings. Each table runs over two pages ordered by margin, and can be used to assess the extent to which a specific feature improves over its majority class. Instead of acting on the aggregate tallies of Table~\ref{tab:where}, a coder acting on Section~\ref{sec:trustmap} decides per feature from the margin and its interval whether to keep a prediction or check it by hand. At the same time, every band tally matches the main text, even though model behaviour differs in terms of the tasks and the datasets used, a fact clearly seen when binary Grambank features (clustered at high base rates with little room above the mode) are compared with multi-valued WALS features (where lower base rates leave wider gains under the margin score, with per-model tables to be included in our release).

\paragraph{Data availability.}
In the three tables below we report the full pooled maps, and we will make our code and data available in order to promote the use of feature-level checks on typological outputs. Specifically, our release will include a) the per-cell prediction logs of all runs, b) the gold tables with family, genus and macroarea labels, c) the scripts for Appendix~\ref{app:dependence}, and d) the four Python scripts (\texttt{inventory.py}, \texttt{build\_matrices.py}, \texttt{analysis.py} and \texttt{agreement.py}) that rebuild all tables in under a minute with zero API calls. Band thresholds are passed as script arguments rather than fixed constants. Two additional models were tested and excluded throughout because almost none of their outputs could be parsed, namely DeepSeek-R1-0528 (at most $1.8\%$ of cells in any setup, $1{,}054$ of $59{,}887$ on WALS-998) and Kimi-K2.5 (none on Grambank-75), while licensing and attribution for all used and released resources are given in Appendix~\ref{app:licences}.

\clearpage
\begin{table*}[p]
\centering\scriptsize
\setlength{\tabcolsep}{3pt}
\begin{tabular}{lrrrrrrrl|lrrrrrrrl}
\toprule
Feature & Base & Acc. & Margin & Lo & Hi & Gen. & F1 & Band & Feature & Base & Acc. & Margin & Lo & Hi & Gen. & F1 & Band \\
\midrule
GB170 & 52 & 91 & +40 & -8 & +41 & 82 & 91 & H/H & GB068 & 70 & 75 & +5 & -10 & +18 & 80 & 68 & M/M \\
GB051 & 53 & 89 & +36 & -2 & +39 & 81 & 89 & H/H & GB035 & 58 & 63 & +5 & -20 & +9 & 51 & 53 & L/M \\
GB030 & 51 & 86 & +35 & -4 & +36 & 83 & 86 & H/H & GB138 & 51 & 56 & +5 & -10 & +10 & 65 & 53 & L/M \\
GB020 & 52 & 84 & +32 & +9 & +37 & 79 & 84 & M/H & GB433 & 76 & 81 & +5 & -13 & +24 & 79 & 75 & M/M \\
GB171 & 53 & 84 & +31 & -1 & +34 & 80 & 84 & M/H & GB260 & 76 & 81 & +5 & -3 & +10 & 81 & 66 & M/M \\
GB072 & 57 & 84 & +28 & +9 & +34 & 69 & 84 & M/H & GB031 & 89 & 94 & +4 & -1 & +7 & 89 & 78 & H/M \\
GB084 & 52 & 78 & +26 & +0 & +30 & 77 & 78 & M/H & GB025 & 68 & 72 & +4 & -6 & +17 & 76 & 55 & M/M \\
GB198 & 55 & 81 & +26 & -2 & +31 & 72 & 81 & M/H & GB431 & 88 & 92 & +4 & -3 & +22 & 98 & 77 & H/M \\
GB070 & 62 & 87 & +26 & +9 & +36 & 89 & 87 & H/H & GB262 & 64 & 68 & +4 & -1 & +6 & 55 & 50 & M/M \\
GB022 & 54 & 78 & +24 & -1 & +31 & 78 & 77 & M/H & GB252 & 57 & 61 & +4 & -25 & +8 & 74 & 55 & L/M \\
GB133 & 60 & 81 & +21 & +8 & +33 & 68 & 80 & M/H & GB043 & 89 & 93 & +4 & -2 & +9 & 89 & 77 & H/M \\
GB193 & 52 & 71 & +19 & +3 & +29 & 73 & 60 & M/H & GB117 & 82 & 85 & +4 & -3 & +16 & 89 & 71 & H/M \\
GB074 & 66 & 84 & +18 & +1 & +28 & 86 & 79 & M/H & GB335 & 88 & 91 & +4 & -3 & +13 & 92 & 82 & H/M \\
GB082 & 56 & 72 & +16 & -19 & +24 & 67 & 70 & M/H & GB184 & 70 & 73 & +3 & -10 & +18 & 68 & 70 & M/M \\
GB275 & 58 & 74 & +16 & -4 & +26 & 87 & 73 & M/H & GB119 & 55 & 58 & +3 & -27 & +11 & 56 & 56 & L/M \\
GB075 & 58 & 73 & +15 & +1 & +23 & 77 & 69 & M/H & GB044 & 82 & 85 & +3 & -8 & +24 & 86 & 78 & H/L \\
GB158 & 57 & 70 & +13 & -27 & +21 & 77 & 64 & M/H & GB093 & 71 & 74 & +3 & -4 & +11 & 82 & 60 & M/L \\
GB250 & 53 & 66 & +13 & -24 & +17 & 80 & 63 & M/H & GB111 & 68 & 71 & +3 & -14 & +18 & 83 & 67 & M/L \\
GB302 & 53 & 65 & +12 & -10 & +16 & 79 & 63 & M/H & GB330 & 79 & 81 & +3 & -4 & +6 & 82 & 64 & M/L \\
GB132 & 64 & 76 & +12 & -0 & +24 & 70 & 71 & M/H & GB306 & 53 & 56 & +2 & -17 & +7 & 60 & 52 & L/L \\
GB313 & 51 & 62 & +12 & -34 & +13 & 70 & 59 & L/H & GB086 & 68 & 70 & +2 & -9 & +14 & 75 & 67 & M/L \\
GB276 & 51 & 62 & +11 & -10 & +13 & 48 & 60 & L/H & GB071 & 79 & 81 & +2 & -10 & +28 & 88 & 76 & M/L \\
GB172 & 75 & 87 & +11 & -1 & +20 & 88 & 84 & H/H & GB257 & 56 & 58 & +2 & -10 & +6 & 48 & 50 & L/L \\
GB410 & 53 & 65 & +11 & -8 & +18 & 76 & 61 & L/H & GB329 & 83 & 85 & +1 & -3 & +12 & 78 & 57 & M/L \\
GB113 & 56 & 66 & +10 & -32 & +19 & 81 & 64 & M/H & GB333 & 88 & 89 & +1 & -1 & +9 & 86 & 64 & H/L \\
GB186 & 74 & 85 & +10 & -6 & +20 & 86 & 79 & M/H & GB148 & 90 & 91 & +1 & -1 & +7 & 87 & 63 & H/L \\
GB188 & 62 & 72 & +10 & -3 & +19 & 65 & 62 & M/M & GB409 & 93 & 94 & +1 & -7 & +11 & 91 & 85 & H/L \\
GB415 & 61 & 70 & +9 & -9 & +23 & 68 & 68 & M/M & GB026 & 90 & 92 & +1 & -2 & +6 & 89 & 65 & H/L \\
GB073 & 67 & 75 & +9 & -10 & +24 & 74 & 73 & M/M & GB263 & 79 & 80 & +1 & -5 & +17 & 82 & 65 & M/L \\
GB120 & 51 & 59 & +9 & -13 & +11 & 57 & 58 & L/M & GB196 & 87 & 88 & +1 & -7 & +22 & 90 & 73 & H/L \\
GB147 & 53 & 61 & +8 & -14 & +15 & 56 & 60 & L/M & GB065 & 51 & 53 & +1 & -21 & +14 & 55 & 41 & L/L \\
GB021 & 74 & 82 & +8 & -9 & +17 & 77 & 76 & M/M & GB081 & 85 & 86 & +1 & -1 & +7 & 79 & 56 & H/L \\
GB421 & 74 & 82 & +8 & -29 & +19 & 81 & 71 & M/M & GB297 & 87 & 88 & +1 & -4 & +14 & 87 & 65 & H/L \\
GB432 & 62 & 70 & +8 & -6 & +24 & 79 & 69 & M/M & GB038 & 96 & 97 & +1 & -1 & +5 & 94 & 78 & H/L \\
GB107 & 61 & 68 & +8 & -10 & +22 & 72 & 66 & M/M & GB156 & 97 & 98 & +1 & -2 & +8 & 100 & 87 & H/L \\
GB159 & 63 & 71 & +8 & -21 & +17 & 66 & 60 & M/M & GB110 & 71 & 72 & +1 & -17 & +10 & 86 & 63 & M/L \\
GB192 & 64 & 72 & +8 & -3 & +12 & 79 & 61 & M/M & GB105 & 58 & 59 & +1 & -17 & +7 & 64 & 53 & L/L \\
GB121 & 61 & 68 & +7 & -11 & +17 & 55 & 66 & M/M & GB149 & 94 & 95 & +0 & -1 & +4 & 94 & 61 & H/L \\
GB090 & 76 & 83 & +7 & -3 & +21 & 93 & 72 & M/M & GB115 & 53 & 53 & +0 & -28 & +7 & 67 & 45 & L/L \\
GB079 & 64 & 71 & +7 & -8 & +24 & 68 & 69 & M/M & GB127 & 83 & 83 & +0 & -5 & +3 & 71 & 58 & M/L \\
GB401 & 51 & 58 & +7 & -54 & +9 & 69 & 53 & L/M & GB327 & 84 & 84 & +0 & -9 & +22 & 87 & 75 & M/L \\
GB028 & 77 & 84 & +7 & -2 & +21 & 84 & 74 & M/M & GB299 & 75 & 75 & +0 & -6 & +11 & 72 & 59 & M/L \\
GB328 & 65 & 72 & +7 & -17 & +18 & 73 & 65 & M/M & GB403 & 63 & 63 & +0 & -17 & +6 & 81 & 53 & L/L \\
GB522 & 79 & 85 & +7 & -3 & +12 & 86 & 71 & H/M & GB197 & 94 & 94 & +0 & -2 & +2 & 94 & 57 & H/L \\
GB092 & 75 & 82 & +6 & -4 & +17 & 92 & 68 & M/M & GB094 & 88 & 88 & +0 & -4 & +10 & 93 & 63 & H/L \\
GB023 & 79 & 85 & +6 & -1 & +11 & 87 & 70 & M/M & GB131 & 91 & 91 & +0 & -10 & +5 & 92 & 79 & H/L \\
GB155 & 62 & 67 & +6 & -33 & +21 & 86 & 65 & M/M & GB166 & 97 & 97 & +0 & -0 & +1 & 97 & 49 & H/L \\
GB057 & 88 & 94 & +6 & +1 & +20 & 88 & 81 & H/M & GB319 & 100 & 100 & +0 & +0 & +0 & 100 &  & H/L \\
GB083 & 78 & 84 & +5 & -5 & +27 & 82 & 77 & M/M & GB052 & 96 & 96 & -0 & -1 & +1 & 94 & 52 & H/L \\
\bottomrule
\end{tabular}
\caption{The per-feature map for Grambank-75 (part 1 of 2). Each feature with its base rate, pooled accuracy, margin and the margin's $95\%$ family-block interval (Lo, Hi), all in percentage points; the accuracy of the genealogical predictor (Gen.); the pooled macro-F1; and its band under raw accuracy and under the margin (H/M/L: high, medium or moderate, low or none). Sorted by margin.}
\label{tab:trustmap-grambank}
\end{table*}

\begin{table*}[p]
\centering\scriptsize
\setlength{\tabcolsep}{3pt}
\begin{tabular}{lrrrrrrrl|lrrrrrrrl}
\toprule
Feature & Base & Acc. & Margin & Lo & Hi & Gen. & F1 & Band & Feature & Base & Acc. & Margin & Lo & Hi & Gen. & F1 & Band \\
\midrule
GB336 & 100 & 100 & -0 & -0 & +0 & 100 &  & H/L & GB122 & 78 & 74 & -4 & -13 & +14 & 78 & 65 & M/L \\
GB315 & 92 & 92 & -0 & -1 & +1 & 92 & 50 & H/L & GB322 & 95 & 91 & -4 & -12 & -1 & 93 & 50 & H/L \\
GB054 & 96 & 96 & -0 & -0 & +1 & 94 & 51 & H/L & GB150 & 68 & 64 & -4 & -14 & +5 & 75 & 48 & L/L \\
GB165 & 100 & 100 & -0 & -0 & +0 & 100 &  & H/L & GB286 & 88 & 84 & -4 & -10 & +0 & 83 & 52 & M/L \\
GB042 & 71 & 71 & -0 & -6 & +4 & 81 & 47 & M/L & GB139 & 76 & 72 & -4 & -9 & -1 & 73 & 52 & M/L \\
GB129 & 98 & 98 & -0 & -2 & +3 & 98 & 72 & H/L & GB135 & 89 & 85 & -4 & -10 & -2 & 82 & 50 & H/L \\
GB320 & 100 & 100 & -0 & -0 & +0 & 100 &  & H/L & GB185 & 76 & 71 & -4 & -18 & +11 & 71 & 66 & M/L \\
GB058 & 99 & 98 & -0 & -1 & +0 & 97 & 50 & H/L & GB134 & 88 & 84 & -5 & -6 & -2 & 84 & 57 & M/L \\
GB036 & 99 & 98 & -0 & -1 & +0 & 99 & 54 & H/L & GB039 & 72 & 67 & -5 & -16 & +12 & 73 & 59 & M/L \\
GB116 & 96 & 95 & -0 & -2 & +1 & 94 & 53 & H/L & GB160 & 60 & 55 & -5 & -30 & +5 & 63 & 52 & L/L \\
GB303 & 98 & 98 & -0 & -1 & +0 & 98 & 50 & H/L & GB296 & 75 & 69 & -6 & -17 & +4 & 73 & 52 & M/L \\
GB270 & 92 & 92 & -0 & -1 & -0 & 89 & 49 & H/L & GB402 & 80 & 74 & -6 & -8 & -4 & 87 & 57 & M/L \\
GB314 & 95 & 95 & -0 & -1 & +0 & 95 & 50 & H/L & GB126 & 68 & 62 & -6 & -21 & +2 & 74 & 49 & L/L \\
GB123 & 57 & 56 & -1 & -23 & +9 & 69 & 51 & L/L & GB108 & 74 & 68 & -6 & -22 & +1 & 76 & 53 & M/L \\
GB151 & 97 & 96 & -1 & -3 & +1 & 97 & 59 & H/L & GB046 & 87 & 80 & -7 & -13 & +9 & 83 & 65 & M/L \\
GB312 & 77 & 76 & -1 & -12 & +13 & 59 & 60 & M/L & GB080 & 87 & 80 & -7 & -13 & -3 & 79 & 55 & M/L \\
GB326 & 69 & 69 & -1 & -13 & +15 & 79 & 65 & M/L & GB321 & 84 & 77 & -7 & -10 & -2 & 86 & 59 & M/L \\
GB167 & 94 & 93 & -1 & -3 & -0 & 92 & 49 & H/L & GB203 & 68 & 61 & -7 & -26 & +0 & 71 & 38 & L/L \\
GB291 & 97 & 96 & -1 & -3 & +0 & 95 & 52 & H/L & GB204 & 70 & 62 & -8 & -20 & -2 & 76 & 43 & L/L \\
GB430 & 98 & 97 & -1 & -3 & +0 & 95 & 58 & H/L & GB266 & 59 & 51 & -8 & -23 & +4 & 64 & 45 & L/L \\
GB309 & 59 & 58 & -1 & -9 & +0 & 59 & 38 & L/L & GB091 & 72 & 63 & -8 & -25 & +23 & 78 & 62 & L/L \\
GB041 & 85 & 84 & -1 & -3 & +0 & 77 & 48 & M/L & GB130 & 85 & 77 & -8 & -21 & -1 & 82 & 52 & M/L \\
GB059 & 79 & 78 & -1 & -6 & +3 & 75 & 57 & M/L & GB325 & 60 & 52 & -8 & -23 & +7 & 64 & 48 & L/L \\
GB095 & 79 & 78 & -1 & -7 & +2 & 77 & 58 & M/L & GB136 & 59 & 50 & -9 & -27 & +6 & 76 & 45 & L/L \\
GB317 & 98 & 97 & -1 & -2 & -0 & 97 & 49 & H/L & GB298 & 81 & 72 & -9 & -23 & +18 & 84 & 64 & M/L \\
GB324 & 92 & 91 & -1 & -2 & -0 & 89 & 49 & H/L & GB146 & 73 & 63 & -10 & -19 & -2 & 78 & 45 & L/L \\
GB152 & 81 & 79 & -2 & -6 & +8 & 79 & 56 & M/L & GB027 & 86 & 76 & -10 & -27 & -2 & 83 & 51 & M/L \\
GB273 & 61 & 60 & -2 & -14 & +12 & 55 & 56 & L/L & GB519 & 68 & 58 & -10 & -20 & +5 & 75 & 50 & L/L \\
GB104 & 96 & 94 & -2 & -5 & -0 & 94 & 56 & H/L & GB265 & 79 & 69 & -10 & -18 & +7 & 84 & 57 & M/L \\
GB124 & 86 & 84 & -2 & -7 & +2 & 85 & 54 & M/L & GB114 & 63 & 52 & -11 & -47 & +12 & 56 & 50 & L/L \\
GB099 & 82 & 80 & -2 & -4 & -1 & 83 & 47 & M/L & GB520 & 84 & 72 & -12 & -25 & +4 & 88 & 58 & M/L \\
GB422 & 92 & 90 & -2 & -11 & +11 & 88 & 70 & H/L & GB305 & 83 & 71 & -12 & -20 & +6 & 82 & 59 & M/L \\
GB300 & 76 & 74 & -2 & -7 & -1 & 77 & 46 & M/L & GB408 & 85 & 72 & -13 & -23 & +19 & 86 & 63 & M/L \\
GB109 & 88 & 86 & -2 & -7 & -1 & 91 & 46 & H/L & GB285 & 100 & 86 & -14 & -22 & -12 & 100 &  & H/L \\
GB264 & 81 & 78 & -2 & -7 & +2 & 78 & 50 & M/L & GB254 & 71 & 56 & -15 & -25 & +1 & 81 & 51 & L/L \\
GB177 & 100 & 97 & -3 & -8 & -1 & 100 &  & H/L & GB304 & 85 & 70 & -15 & -27 & -1 & 85 & 56 & M/L \\
GB089 & 70 & 68 & -3 & -18 & +26 & 72 & 66 & M/L & GB253 & 73 & 57 & -16 & -38 & +0 & 69 & 54 & L/L \\
GB137 & 74 & 72 & -3 & -12 & +8 & 74 & 60 & M/L & GB331 & 83 & 67 & -17 & -20 & -10 & 85 & 54 & M/L \\
GB053 & 77 & 74 & -3 & -20 & +6 & 77 & 64 & M/L & GB047 & 96 & 79 & -17 & -28 & -11 & 93 & 54 & M/L \\
GB140 & 61 & 58 & -3 & -18 & +4 & 54 & 51 & L/L & GB318 & 92 & 75 & -18 & -25 & -1 & 89 & 49 & M/L \\
GB334 & 97 & 94 & -3 & -7 & +1 & 95 & 56 & H/L & GB521 & 91 & 68 & -23 & -29 & -11 & 88 & 47 & M/L \\
GB118 & 84 & 81 & -3 & -14 & +7 & 88 & 60 & M/L & GB048 & 94 & 71 & -23 & -40 & -14 & 92 & 51 & M/L \\
GB103 & 89 & 86 & -3 & -6 & +2 & 92 & 61 & H/L & GB256 & 95 & 71 & -24 & -28 & -19 & 93 & 43 & M/L \\
GB316 & 94 & 91 & -3 & -5 & +0 & 92 & 50 & H/L & GB187 & 87 & 63 & -24 & -41 & -13 & 85 & 54 & L/L \\
GB037 & 93 & 90 & -3 & -6 & -2 & 89 & 49 & H/L & GB400 & 87 & 63 & -24 & -30 & -10 & 85 & 50 & L/L \\
GB323 & 76 & 72 & -3 & -15 & +2 & 73 & 54 & M/L & GB301 & 78 & 52 & -27 & -33 & -9 & 75 & 41 & L/L \\
GB096 & 92 & 88 & -4 & -10 & -1 & 92 & 52 & H/L & GB069 & 87 & 55 & -32 & -45 & -14 & 81 & 46 & L/L \\
GB024 & 81 & 77 & -4 & -10 & +1 & 74 & 44 & M/L & GB049 & 91 & 47 & -43 & -55 & -26 & 88 & 40 & L/L \\
GB098 & 82 & 78 & -4 & -10 & +1 & 82 & 59 & M/L &  &  &  &  &  &  &  &  &  \\
\bottomrule
\end{tabular}
\caption{The per-feature map for Grambank-75 (part 2 of 2), continued.}

\end{table*}

\begin{table*}[p]
\centering\scriptsize
\setlength{\tabcolsep}{3pt}
\begin{tabular}{lrrrrrrrl|lrrrrrrrl}
\toprule
Feature & Base & Acc. & Margin & Lo & Hi & Gen. & F1 & Band & Feature & Base & Acc. & Margin & Lo & Hi & Gen. & F1 & Band \\
\midrule
30A & 36 & 85 & +48 & -1 & +51 & 77 & 84 & M/H & 112A & 67 & 69 & +2 & -4 & +16 & 64 & 31 & M/L \\
32A & 55 & 89 & +34 & -0 & +45 & 55 & 68 & H/H & 88A & 77 & 79 & +2 & -6 & +20 & 79 & 49 & M/L \\
37A & 37 & 68 & +31 & -33 & +40 & 37 & 48 & M/H & 96A & 71 & 72 & +1 & -6 & +23 & 63 & 41 & M/L \\
31A & 64 & 92 & +29 & -1 & +44 & 68 & 92 & H/H & 90A & 79 & 80 & +1 & -8 & +21 & 76 & 54 & M/L \\
29A & 41 & 66 & +25 & -11 & +31 & 59 & 61 & M/H & 131A & 92 & 93 & +1 & -4 & +3 & 92 & 77 & H/L \\
55A & 55 & 80 & +25 & +6 & +41 & 45 & 69 & M/H & 45A & 56 & 57 & +1 & -39 & +8 & 53 & 39 & L/L \\
65A & 50 & 75 & +25 & -18 & +31 & 54 & 73 & M/H & 109A & 91 & 92 & +0 & -7 & +10 & 91 & 49 & H/L \\
49A & 39 & 63 & +24 & +4 & +36 & 42 & 42 & L/H & 16A & 31 & 31 & +0 & -47 & +4 & 31 & 17 & L/L \\
27A & 48 & 72 & +24 & -45 & +33 & 52 & 52 & M/H & 4A & 68 & 68 & -0 & -15 & +13 & 54 & 38 & M/L \\
51A & 54 & 73 & +19 & +11 & +41 & 57 & 39 & M/H & 41A & 67 & 66 & -0 & -17 & +17 & 50 & 42 & M/L \\
21A & 40 & 59 & +19 & -21 & +26 & 30 & 43 & L/H & 26A & 71 & 71 & -0 & -20 & +21 & 74 & 41 & M/L \\
122A & 57 & 73 & +16 & -10 & +25 & 57 & 48 & M/H & 12A & 56 & 55 & -1 & -28 & +6 & 48 & 50 & L/L \\
98A & 55 & 71 & +16 & -2 & +30 & 50 & 46 & M/H & 144R & 44 & 43 & -1 & -56 & +7 & 44 & 27 & L/L \\
11A & 71 & 87 & +16 & +0 & +38 & 75 & 64 & H/H & 78A & 56 & 54 & -1 & -8 & +5 & 52 & 18 & L/L \\
2A & 50 & 65 & +15 & -10 & +22 & 75 & 60 & M/H & 60A & 56 & 55 & -1 & -14 & +6 & 56 & 23 & L/L \\
81A & 67 & 81 & +15 & +6 & +41 & 54 & 62 & M/H & 79B & 71 & 70 & -2 & -3 & +2 & 64 & 33 & M/L \\
93A & 56 & 71 & +15 & -27 & +20 & 47 & 47 & M/H & 69A & 68 & 67 & -2 & -13 & +19 & 63 & 45 & M/L \\
97A & 41 & 55 & +14 & -1 & +26 & 62 & 42 & L/H & 125A & 42 & 40 & -2 & -29 & +6 & 26 & 31 & L/L \\
28A & 45 & 59 & +14 & -40 & +20 & 50 & 45 & L/H & 106A & 62 & 60 & -2 & -15 & +0 & 71 & 42 & L/L \\
87A & 62 & 75 & +13 & -12 & +21 & 79 & 50 & M/H & 6A & 82 & 80 & -2 & -6 & +3 & 79 & 37 & M/L \\
40A & 59 & 72 & +13 & -31 & +21 & 64 & 47 & M/H & 71A & 45 & 43 & -2 & -40 & +4 & 66 & 28 & L/L \\
79A & 39 & 52 & +13 & -18 & +18 & 61 & 46 & L/H & 102A & 50 & 48 & -2 & -28 & +24 & 42 & 36 & L/L \\
81B & 75 & 87 & +12 & +0 & +16 & 75 & 83 & H/H & 82A & 77 & 74 & -3 & -17 & +4 & 69 & 51 & M/L \\
85A & 76 & 89 & +12 & +0 & +37 & 82 & 60 & H/H & 50A & 32 & 30 & -3 & -23 & +8 & 39 & 26 & L/L \\
86A & 55 & 67 & +12 & -1 & +32 & 47 & 47 & M/H & 108A & 100 & 97 & -3 & -9 & +0 & 100 &  & H/L \\
13A & 78 & 89 & +11 & +2 & +37 & 78 & 68 & H/H & 15A & 41 & 37 & -3 & -41 & +4 & 59 & 20 & L/L \\
44A & 42 & 53 & +11 & -22 & +25 & 58 & 43 & L/H & 75A & 83 & 79 & -3 & -20 & +10 & 89 & 51 & M/L \\
138A & 50 & 60 & +10 & -18 & +16 & 58 & 47 & L/H & 25B & 86 & 82 & -3 & -24 & +16 & 81 & 71 & M/L \\
38A & 41 & 51 & +10 & -31 & +19 & 44 & 41 & L/M & 1A & 57 & 54 & -4 & -20 & +18 & 61 & 38 & L/L \\
123A & 45 & 55 & +9 & -16 & +23 & 55 & 31 & L/M & 46A & 47 & 43 & -4 & -12 & -2 & 34 & 18 & L/L \\
83A & 77 & 84 & +8 & -4 & +42 & 72 & 59 & M/M & 143G & 100 & 96 & -4 & -9 & -2 & 100 &  & H/L \\
92A & 36 & 43 & +7 & -9 & +14 & 50 & 28 & L/M & 68A & 46 & 42 & -4 & -44 & +9 & 35 & 38 & L/L \\
95A & 68 & 75 & +7 & -3 & +36 & 74 & 41 & M/M & 144B & 88 & 84 & -4 & -10 & -2 & 84 & 36 & M/L \\
99A & 68 & 75 & +6 & -20 & +15 & 73 & 47 & M/M & 3A & 46 & 42 & -4 & -27 & +6 & 54 & 23 & L/L \\
136B & 55 & 61 & +6 & -43 & +15 & 80 & 56 & L/M & 129A & 77 & 73 & -4 & -11 & -2 & 84 & 48 & M/L \\
136A & 50 & 56 & +6 & -34 & +8 & 70 & 49 & L/M & 144X & 100 & 96 & -4 & -5 & -3 & 100 &  & H/L \\
48A & 69 & 74 & +5 & -13 & +13 & 85 & 39 & M/M & 101A & 40 & 36 & -4 & -20 & +29 & 37 & 24 & L/L \\
70A & 46 & 51 & +5 & -11 & +17 & 59 & 27 & L/M & 115A & 72 & 67 & -5 & -14 & -2 & 78 & 31 & M/L \\
118A & 78 & 83 & +5 & -6 & +19 & 84 & 53 & M/M & 108B & 100 & 95 & -5 & -10 & -2 & 100 &  & H/L \\
7A & 89 & 94 & +5 & -2 & +21 & 86 & 67 & H/M & 105A & 70 & 64 & -5 & -17 & +5 & 70 & 40 & L/L \\
100A & 77 & 81 & +4 & -10 & +32 & 73 & 78 & M/M & 8A & 93 & 87 & -5 & -8 & +6 & 89 & 47 & H/L \\
117A & 43 & 47 & +4 & -52 & +12 & 68 & 34 & L/M & 116A & 63 & 58 & -6 & -19 & -0 & 74 & 36 & L/L \\
67A & 69 & 73 & +4 & -1 & +18 & 62 & 70 & M/M & 130A & 100 & 94 & -6 & -9 & -5 & 100 &  & H/L \\
10A & 91 & 94 & +3 & -14 & +11 & 86 & 85 & H/M & 36A & 54 & 47 & -6 & -26 & +6 & 50 & 30 & L/L \\
39A & 77 & 80 & +3 & -8 & +27 & 86 & 50 & M/M & 22A & 45 & 39 & -6 & -24 & +17 & 40 & 40 & L/L \\
74A & 83 & 86 & +3 & -6 & +14 & 86 & 44 & H/M & 73A & 96 & 89 & -7 & -18 & -2 & 93 & 47 & H/L \\
77A & 56 & 58 & +2 & -4 & +12 & 63 & 39 & L/L & 107A & 96 & 89 & -7 & -20 & -2 & 92 & 52 & H/L \\
23A & 52 & 55 & +2 & -14 & +16 & 43 & 40 & L/L & 121A & 48 & 41 & -7 & -62 & +6 & 52 & 33 & L/L \\
24A & 57 & 59 & +2 & -10 & +12 & 52 & 26 & L/L & 57A & 77 & 70 & -7 & -32 & +37 & 90 & 68 & M/L \\
\bottomrule
\end{tabular}
\caption{The per-feature map for WALS-75 (part 1 of 2). Each feature with its base rate, pooled accuracy, margin and the margin's $95\%$ family-block interval (Lo, Hi), all in percentage points; the accuracy of the genealogical predictor (Gen.); the pooled macro-F1; and its band under raw accuracy and under the margin (H/M/L: high, medium or moderate, low or none). Sorted by margin.}
\label{tab:trustmap-wals75}
\end{table*}

\begin{table*}[p]
\centering\scriptsize
\setlength{\tabcolsep}{3pt}
\begin{tabular}{lrrrrrrrl|lrrrrrrrl}
\toprule
Feature & Base & Acc. & Margin & Lo & Hi & Gen. & F1 & Band & Feature & Base & Acc. & Margin & Lo & Hi & Gen. & F1 & Band \\
\midrule
94A & 86 & 78 & -8 & -17 & +7 & 86 & 40 & M/L & 56A & 53 & 23 & -30 & -80 & -3 & 53 & 16 & L/L \\
120A & 62 & 54 & -8 & -30 & +7 & 66 & 51 & L/L & 20A & 70 & 40 & -30 & -57 & +12 & 75 & 31 & L/L \\
111A & 71 & 62 & -8 & -14 & +6 & 79 & 32 & L/L & 110A & 63 & 31 & -32 & -54 & -4 & 63 & 20 & L/L \\
33A & 86 & 78 & -9 & -31 & +11 & 84 & 53 & M/L & 113A & 60 & 27 & -33 & -47 & -2 & 52 & 21 & L/L \\
14A & 59 & 50 & -9 & -30 & +26 & 66 & 42 & L/L & 128A & 74 & 41 & -33 & -58 & -22 & 84 & 36 & L/L \\
18A & 100 & 91 & -9 & -15 & -7 & 100 &  & H/L & 143B & 50 & 17 & -33 & -100 & -33 & 0 & 15 & L/L \\
5A & 79 & 68 & -10 & -25 & +3 & 75 & 39 & M/L & 137A & 100 & 67 & -33 & -40 & -22 & 100 &  & M/L \\
104A & 77 & 66 & -10 & -22 & +4 & 69 & 34 & M/L & 144E & 57 & 23 & -35 & -35 & -35 & 57 & 19 & L/L \\
34A & 81 & 70 & -11 & -30 & +15 & 89 & 58 & M/L & 35A & 62 & 26 & -36 & -60 & -14 & 62 & 15 & L/L \\
89A & 95 & 83 & -11 & -21 & -5 & 95 & 38 & M/L & 143E & 77 & 40 & -37 & -46 & -8 & 79 & 25 & L/L \\
62A & 31 & 19 & -11 & -32 & -0 & 19 & 7 & L/L & 114A & 60 & 22 & -38 & -51 & -5 & 44 & 12 & L/L \\
19A & 86 & 74 & -12 & -16 & -6 & 82 & 58 & M/L & 80A & 100 & 61 & -39 & -50 & -3 & 100 &  & L/L \\
63A & 90 & 78 & -12 & -29 & +1 & 87 & 56 & M/L & 90E & 100 & 60 & -40 & -40 & -40 & 0 &  & L/L \\
91A & 87 & 75 & -12 & -17 & +3 & 87 & 34 & M/L & 42A & 78 & 38 & -41 & -53 & -8 & 78 & 24 & L/L \\
90C & 97 & 84 & -12 & -14 & -2 & 94 & 45 & M/L & 144Q & 100 & 59 & -41 & -50 & -23 & 100 &  & L/L \\
144A & 38 & 26 & -13 & -40 & -6 & 51 & 16 & L/L & 142A & 61 & 19 & -42 & -61 & -16 & 48 & 11 & L/L \\
143C & 33 & 21 & -13 & -89 & -13 & 0 & 19 & L/L & 21B & 70 & 28 & -42 & -84 & -20 & 90 & 26 & L/L \\
143A & 54 & 40 & -13 & -26 & -5 & 67 & 20 & L/L & 64A & 86 & 44 & -42 & -61 & +2 & 86 & 39 & L/L \\
47A & 59 & 45 & -13 & -91 & +3 & 79 & 36 & L/L & 144J & 73 & 29 & -44 & -69 & -40 & 73 & 20 & L/L \\
90B & 86 & 72 & -13 & -23 & +2 & 86 & 48 & M/L & 144P & 100 & 53 & -47 & -53 & -36 & 100 &  & L/L \\
54A & 43 & 29 & -14 & -54 & -5 & 57 & 20 & L/L & 133A & 88 & 40 & -47 & -62 & -27 & 88 & 21 & L/L \\
103A & 54 & 39 & -15 & -37 & +4 & 42 & 42 & L/L & 144W & 100 & 46 & -54 & -63 & -50 & 100 &  & L/L \\
66A & 81 & 66 & -15 & -36 & +18 & 88 & 71 & M/L & 124A & 77 & 17 & -60 & -84 & -41 & 73 & 20 & L/L \\
25A & 52 & 37 & -16 & -61 & +5 & 52 & 24 & L/L & 72A & 78 & 12 & -67 & -83 & -23 & 78 & 12 & L/L \\
144G & 33 & 17 & -17 & -86 & -17 & 0 & 15 & L/L & 58B & 100 & 32 & -68 & -74 & -58 & 100 &  & L/L \\
144D & 47 & 30 & -17 & -42 & -12 & 63 & 10 & L/L & 144K & 93 & 25 & -69 & -69 & -63 & 93 & 23 & L/L \\
43A & 38 & 21 & -17 & -40 & -7 & 24 & 11 & L/L & 90D & 100 & 29 & -71 & -86 & -60 & 100 &  & L/L \\
109B & 91 & 75 & -17 & -29 & -2 & 91 & 39 & M/L & 144H & 100 & 29 & -71 & -76 & -51 & 100 &  & L/L \\
144S & 56 & 38 & -17 & -66 & +2 & 56 & 32 & L/L & 144M & 100 & 23 & -77 & -77 & -77 & 100 &  & L/L \\
61A & 56 & 38 & -18 & -30 & -7 & 50 & 18 & L/L & 132A & 100 & 23 & -77 & -90 & -72 & 100 &  & L/L \\
144L & 33 & 16 & -18 & -80 & -10 & 22 & 13 & L/L & 144N & 100 & 22 & -78 & -78 & -78 & 0 &  & L/L \\
52A & 53 & 35 & -18 & -45 & +1 & 47 & 20 & L/L & 144C & 100 & 20 & -80 & -80 & -80 & 0 &  & L/L \\
127A & 50 & 32 & -18 & -60 & -16 & 30 & 32 & L/L & 144F & 100 & 0 & -100 & -100 & -100 & 0 &  & L/L \\
59A & 100 & 81 & -19 & -22 & -17 & 100 &  & M/L &  &  &  &  &  &  &  &  &  \\
17A & 56 & 36 & -20 & -67 & -6 & 44 & 26 & L/L &  &  &  &  &  &  &  &  &  \\
9A & 61 & 41 & -20 & -45 & +18 & 74 & 43 & L/L &  &  &  &  &  &  &  &  &  \\
144V & 100 & 80 & -20 & -22 & -17 & 100 &  & M/L &  &  &  &  &  &  &  &  &  \\
76A & 71 & 51 & -20 & -28 & -10 & 66 & 28 & L/L &  &  &  &  &  &  &  &  &  \\
53A & 59 & 38 & -21 & -35 & -3 & 65 & 18 & L/L &  &  &  &  &  &  &  &  &  \\
126A & 55 & 33 & -22 & -46 & -1 & 45 & 29 & L/L &  &  &  &  &  &  &  &  &  \\
135A & 100 & 77 & -23 & -44 & -15 & 100 &  & M/L &  &  &  &  &  &  &  &  &  \\
144I & 69 & 45 & -24 & -44 & -20 & 72 & 17 & L/L &  &  &  &  &  &  &  &  &  \\
84A & 69 & 44 & -24 & -46 & +5 & 69 & 34 & L/L &  &  &  &  &  &  &  &  &  \\
144T & 67 & 42 & -24 & -57 & -8 & 33 & 36 & L/L &  &  &  &  &  &  &  &  &  \\
143F & 64 & 39 & -25 & -42 & -5 & 77 & 33 & L/L &  &  &  &  &  &  &  &  &  \\
137B & 80 & 54 & -26 & -45 & -4 & 90 & 40 & L/L &  &  &  &  &  &  &  &  &  \\
58A & 100 & 72 & -28 & -52 & -11 & 100 &  & M/L &  &  &  &  &  &  &  &  &  \\
119A & 72 & 44 & -28 & -42 & -6 & 69 & 37 & L/L &  &  &  &  &  &  &  &  &  \\
134A & 100 & 70 & -30 & -53 & -19 & 100 &  & M/L &  &  &  &  &  &  &  &  &  \\
\bottomrule
\end{tabular}
\caption{The per-feature map for WALS-75 (part 2 of 2), continued.}

\end{table*}

\begin{table*}[p]
\centering\scriptsize
\setlength{\tabcolsep}{3pt}
\begin{tabular}{lrrrrrrrl|lrrrrrrrl}
\toprule
Feature & Base & Acc. & Margin & Lo & Hi & Gen. & F1 & Band & Feature & Base & Acc. & Margin & Lo & Hi & Gen. & F1 & Band \\
\midrule
81A & 39 & 62 & +23 & +9 & +26 & 68 & 33 & L/H & 44A & 66 & 66 & -0 & -5 & +5 & 73 & 23 & M/L \\
83A & 50 & 70 & +21 & +6 & +25 & 81 & 50 & M/H & 48A & 55 & 54 & -0 & -3 & +2 & 65 & 29 & L/L \\
85A & 46 & 65 & +19 & +1 & +21 & 81 & 27 & L/H & 79A & 64 & 63 & -1 & -8 & +8 & 71 & 34 & L/L \\
95A & 43 & 60 & +18 & +1 & +21 & 75 & 30 & L/H & 26A & 40 & 40 & -1 & -4 & +3 & 55 & 20 & L/L \\
4A & 33 & 49 & +16 & +4 & +21 & 56 & 35 & L/H & 134A & 63 & 62 & -1 & -12 & +16 & 69 & 20 & L/L \\
32A & 58 & 72 & +14 & +1 & +27 & 72 & 63 & M/H & 21A & 46 & 45 & -1 & -18 & +3 & 57 & 31 & L/L \\
81B & 38 & 51 & +14 & -4 & +22 & 48 & 35 & L/H & 56A & 37 & 36 & -1 & -17 & +3 & 57 & 25 & L/L \\
51A & 42 & 55 & +13 & -0 & +16 & 65 & 17 & L/H & 74A & 68 & 67 & -1 & -6 & +4 & 68 & 37 & M/L \\
23A & 28 & 41 & +13 & +5 & +15 & 40 & 25 & L/H & 71A & 36 & 35 & -1 & -7 & +4 & 40 & 24 & L/L \\
31A & 58 & 71 & +13 & -2 & +26 & 78 & 56 & M/H & 106A & 56 & 54 & -1 & -5 & +2 & 59 & 23 & L/L \\
118A & 37 & 50 & +13 & -4 & +16 & 76 & 38 & L/H & 40A & 40 & 38 & -2 & -13 & +4 & 58 & 22 & L/L \\
13A & 61 & 73 & +12 & +3 & +21 & 76 & 62 & M/H & 133A & 26 & 24 & -2 & -18 & +6 & 33 & 17 & L/L \\
30A & 58 & 70 & +12 & -2 & +26 & 72 & 53 & M/H & 144B & 58 & 56 & -2 & -3 & -0 & 72 & 18 & L/L \\
130B & 62 & 73 & +11 & -1 & +28 & 77 & 60 & M/H & 50A & 32 & 29 & -2 & -17 & +0 & 52 & 17 & L/L \\
57A & 39 & 50 & +11 & -0 & +17 & 67 & 33 & L/H & 109A & 55 & 53 & -2 & -8 & +3 & 57 & 13 & L/L \\
88A & 46 & 56 & +10 & -11 & +12 & 79 & 18 & L/H & 39B & 57 & 54 & -2 & -2 & -2 & 57 & 43 & L/L \\
49A & 39 & 48 & +9 & +2 & +16 & 41 & 24 & L/M & 117A & 25 & 22 & -2 & -21 & +3 & 53 & 17 & L/L \\
89A & 48 & 57 & +9 & -5 & +11 & 80 & 26 & L/M & 129A & 62 & 59 & -2 & -7 & +1 & 72 & 42 & L/L \\
97A & 36 & 45 & +8 & -2 & +17 & 70 & 31 & L/M & 41A & 53 & 51 & -3 & -8 & +2 & 48 & 18 & L/L \\
67A & 50 & 58 & +8 & -7 & +9 & 56 & 53 & L/M & 101A & 60 & 57 & -3 & -8 & +2 & 65 & 23 & L/L \\
45A & 66 & 74 & +8 & -5 & +23 & 72 & 46 & M/M & 11A & 93 & 90 & -3 & -5 & -1 & 93 & 38 & H/L \\
75A & 38 & 45 & +7 & -13 & +17 & 55 & 39 & L/M & 125A & 60 & 57 & -3 & -7 & +0 & 62 & 34 & L/L \\
86A & 54 & 61 & +7 & -9 & +15 & 81 & 41 & L/M & 144O & 10 & 7 & -3 & -23 & -4 & 20 & 2 & L/L \\
143D & 17 & 23 & +7 & -80 & +6 & 0 & 12 & L/M & 10A & 76 & 73 & -3 & -10 & +5 & 82 & 66 & M/L \\
2A & 51 & 57 & +6 & +2 & +10 & 65 & 43 & L/M & 96A & 50 & 46 & -3 & -13 & +9 & 71 & 29 & L/L \\
24A & 44 & 49 & +6 & -0 & +11 & 53 & 25 & L/M & 144I & 36 & 32 & -3 & -19 & +1 & 56 & 13 & L/L \\
66A & 41 & 46 & +5 & -11 & +8 & 65 & 32 & L/M & 130A & 88 & 84 & -4 & -5 & -2 & 88 & 49 & M/L \\
107A & 56 & 61 & +5 & -6 & +14 & 74 & 55 & L/M & 8A & 69 & 65 & -4 & -7 & -1 & 66 & 28 & M/L \\
1A & 35 & 40 & +4 & -1 & +9 & 45 & 34 & L/M & 99A & 46 & 42 & -4 & -21 & +7 & 57 & 19 & L/L \\
37A & 35 & 39 & +4 & -8 & +10 & 47 & 22 & L/M & 120A & 54 & 50 & -4 & -24 & +4 & 73 & 39 & L/L \\
54A & 37 & 40 & +4 & -4 & +10 & 63 & 20 & L/M & 27A & 74 & 70 & -4 & -13 & +6 & 80 & 46 & M/L \\
12A & 55 & 59 & +3 & -1 & +9 & 63 & 44 & L/M & 63A & 59 & 55 & -4 & -17 & +3 & 70 & 47 & L/L \\
29A & 41 & 44 & +3 & -9 & +12 & 55 & 39 & L/M & 144M & 14 & 10 & -4 & -17 & -2 & 23 & 3 & L/L \\
87A & 62 & 65 & +3 & -2 & +10 & 81 & 28 & M/L & 144E & 11 & 7 & -4 & -17 & -3 & 9 & 2 & L/L \\
55A & 73 & 76 & +3 & -2 & +9 & 76 & 50 & M/L & 73A & 87 & 83 & -4 & -8 & -0 & 89 & 57 & M/L \\
144U & 7 & 9 & +3 & -42 & +1 & 0 & 4 & L/L & 33A & 47 & 43 & -5 & -10 & +1 & 61 & 18 & L/L \\
112A & 46 & 48 & +2 & -1 & +5 & 58 & 17 & L/L & 62A & 27 & 22 & -5 & -20 & +3 & 47 & 10 & L/L \\
65A & 54 & 56 & +2 & -12 & +11 & 58 & 50 & L/L & 98A & 51 & 47 & -5 & -18 & +10 & 60 & 26 & L/L \\
78A & 46 & 48 & +2 & -5 & +9 & 54 & 22 & L/L & 144G & 21 & 17 & -5 & -24 & -2 & 7 & 5 & L/L \\
77A & 46 & 48 & +2 & -6 & +6 & 57 & 39 & L/L & 52A & 66 & 61 & -5 & -8 & -2 & 69 & 28 & L/L \\
38A & 38 & 40 & +2 & -1 & +4 & 44 & 19 & L/L & 3A & 42 & 37 & -5 & -11 & +1 & 39 & 30 & L/L \\
92A & 39 & 40 & +1 & -8 & +4 & 48 & 16 & L/L & 144F & 20 & 15 & -5 & -24 & -3 & 18 & 2 & L/L \\
122A & 74 & 75 & +1 & -3 & +7 & 77 & 37 & M/L & 79B & 81 & 75 & -6 & -7 & -4 & 76 & 25 & M/L \\
138A & 52 & 52 & +1 & -14 & +12 & 69 & 48 & L/L & 105A & 49 & 43 & -6 & -15 & +4 & 56 & 26 & L/L \\
91A & 48 & 48 & +0 & -9 & +2 & 70 & 28 & L/L & 53A & 32 & 26 & -6 & -19 & +4 & 55 & 16 & L/L \\
102A & 52 & 52 & +0 & -3 & +4 & 56 & 25 & L/L & 76A & 51 & 45 & -6 & -20 & +9 & 50 & 37 & L/L \\
123A & 48 & 48 & +0 & -11 & +13 & 57 & 29 & L/L & 111A & 82 & 76 & -6 & -8 & -4 & 81 & 29 & M/L \\
143B & 27 & 27 & -0 & -15 & +2 & 46 & 5 & L/L & 126A & 48 & 42 & -6 & -19 & +7 & 54 & 33 & L/L \\
69A & 56 & 55 & -0 & -6 & +5 & 68 & 25 & L/L & 131A & 65 & 59 & -6 & -12 & +0 & 66 & 29 & L/L \\
\bottomrule
\end{tabular}
\caption{The per-feature map for WALS-998 (part 1 of 2). Each feature with its base rate, pooled accuracy, margin and the margin's $95\%$ family-block interval (Lo, Hi), all in percentage points; the accuracy of the genealogical predictor (Gen.); the pooled macro-F1; and its band under raw accuracy and under the margin (H/M/L: high, medium or moderate, low or none). Sorted by margin.}
\label{tab:trustmap-wals998}
\end{table*}

\begin{table*}[p]
\centering\scriptsize
\setlength{\tabcolsep}{3pt}
\begin{tabular}{lrrrrrrrl|lrrrrrrrl}
\toprule
Feature & Base & Acc. & Margin & Lo & Hi & Gen. & F1 & Band & Feature & Base & Acc. & Margin & Lo & Hi & Gen. & F1 & Band \\
\midrule
6A & 82 & 76 & -6 & -11 & +0 & 84 & 38 & M/L & 34A & 45 & 26 & -19 & -28 & -9 & 44 & 19 & L/L \\
108A & 77 & 70 & -7 & -12 & -1 & 75 & 40 & M/L & 9A & 52 & 33 & -19 & -38 & -2 & 74 & 31 & L/L \\
59A & 52 & 45 & -7 & -13 & -2 & 48 & 24 & L/L & 19A & 79 & 59 & -19 & -28 & -9 & 81 & 44 & L/L \\
94A & 61 & 53 & -7 & -15 & +4 & 69 & 25 & L/L & 93A & 67 & 47 & -20 & -30 & -5 & 84 & 30 & L/L \\
10B & 33 & 26 & -8 & -67 & -1 & 17 & 15 & L/L & 141A & 60 & 40 & -20 & -90 & +2 & 60 & 40 & L/L \\
144D & 26 & 19 & -8 & -15 & -3 & 42 & 5 & L/L & 90E & 37 & 17 & -20 & -59 & -6 & 63 & 13 & L/L \\
144X & 95 & 87 & -8 & -10 & -6 & 95 & 24 & H/L & 144R & 57 & 36 & -20 & -30 & -13 & 63 & 11 & L/L \\
82A & 77 & 69 & -8 & -13 & -3 & 83 & 47 & M/L & 143E & 54 & 33 & -21 & -28 & -12 & 68 & 21 & L/L \\
64A & 53 & 46 & -8 & -24 & +1 & 65 & 26 & L/L & 113A & 44 & 23 & -21 & -32 & -14 & 47 & 18 & L/L \\
115A & 84 & 76 & -8 & -10 & -5 & 84 & 24 & M/L & 61A & 57 & 36 & -21 & -28 & -14 & 55 & 11 & L/L \\
47A & 56 & 48 & -8 & -24 & +2 & 76 & 40 & L/L & 25A & 52 & 31 & -21 & -35 & -6 & 49 & 25 & L/L \\
119A & 68 & 58 & -9 & -18 & -1 & 83 & 44 & L/L & 17A & 51 & 30 & -21 & -30 & -12 & 56 & 16 & L/L \\
144A & 25 & 15 & -10 & -17 & -4 & 38 & 6 & L/L & 144Q & 89 & 68 & -21 & -25 & -17 & 89 & 21 & M/L \\
100A & 58 & 48 & -10 & -16 & -5 & 59 & 28 & L/L & 15A & 55 & 34 & -22 & -28 & -15 & 50 & 14 & L/L \\
7A & 73 & 63 & -10 & -18 & -2 & 77 & 25 & L/L & 35A & 44 & 22 & -22 & -30 & -13 & 47 & 10 & L/L \\
143A & 41 & 31 & -10 & -16 & -4 & 55 & 6 & L/L & 121A & 49 & 26 & -22 & -46 & +0 & 64 & 19 & L/L \\
39A & 60 & 50 & -10 & -24 & +5 & 68 & 21 & L/L & 109B & 55 & 33 & -22 & -30 & -16 & 51 & 17 & L/L \\
46A & 60 & 50 & -10 & -15 & -7 & 76 & 15 & L/L & 124A & 53 & 29 & -24 & -35 & -12 & 54 & 19 & L/L \\
144L & 24 & 14 & -11 & -18 & -4 & 35 & 3 & L/L & 136A & 86 & 62 & -24 & -31 & -17 & 94 & 28 & L/L \\
144Y & 25 & 14 & -11 & -56 & -7 & 42 & 5 & L/L & 90D & 41 & 16 & -25 & -43 & -11 & 37 & 8 & L/L \\
143G & 99 & 88 & -11 & -15 & -7 & 99 & 26 & H/L & 144N & 35 & 10 & -26 & -43 & -7 & 21 & 2 & L/L \\
144S & 41 & 30 & -11 & -21 & -3 & 53 & 7 & L/L & 18A & 89 & 63 & -26 & -31 & -20 & 93 & 31 & L/L \\
144C & 25 & 14 & -11 & -45 & -6 & 46 & 7 & L/L & 144P & 93 & 67 & -26 & -31 & -22 & 91 & 20 & M/L \\
90F & 88 & 76 & -11 & -20 & -10 & 88 & 43 & M/L & 144K & 67 & 40 & -27 & -40 & -17 & 73 & 17 & L/L \\
14A & 45 & 33 & -11 & -19 & -4 & 46 & 21 & L/L & 103A & 48 & 21 & -27 & -36 & -17 & 50 & 14 & L/L \\
90C & 93 & 81 & -11 & -13 & -10 & 91 & 33 & M/L & 16A & 50 & 21 & -29 & -36 & -23 & 46 & 11 & L/L \\
22A & 37 & 25 & -12 & -20 & -5 & 28 & 20 & L/L & 144H & 92 & 62 & -30 & -40 & -20 & 89 & 18 & L/L \\
90G & 40 & 28 & -12 & -90 & +3 & 0 & 16 & L/L & 136B & 75 & 45 & -30 & -46 & -12 & 85 & 43 & L/L \\
108B & 80 & 67 & -12 & -18 & -6 & 82 & 33 & M/L & 137A & 86 & 56 & -30 & -35 & -24 & 88 & 25 & L/L \\
116A & 62 & 49 & -12 & -16 & -9 & 63 & 20 & L/L & 144V & 77 & 44 & -33 & -42 & -24 & 77 & 9 & L/L \\
68A & 50 & 37 & -13 & -23 & -4 & 56 & 34 & L/L & 42A & 71 & 38 & -33 & -43 & -21 & 74 & 23 & L/L \\
143C & 23 & 9 & -14 & -26 & -6 & 28 & 2 & L/L & 110A & 59 & 26 & -33 & -47 & -20 & 56 & 20 & L/L \\
104A & 48 & 34 & -14 & -20 & -7 & 51 & 21 & L/L & 25B & 93 & 59 & -34 & -40 & -29 & 93 & 45 & L/L \\
114A & 38 & 24 & -14 & -21 & -8 & 42 & 10 & L/L & 20A & 76 & 41 & -35 & -45 & -26 & 75 & 20 & L/L \\
127A & 54 & 40 & -14 & -26 & +1 & 59 & 32 & L/L & 80A & 82 & 42 & -40 & -47 & -31 & 82 & 16 & L/L \\
90A & 70 & 56 & -14 & -24 & -0 & 80 & 20 & L/L & 58A & 83 & 43 & -40 & -49 & -30 & 82 & 40 & L/L \\
132A & 52 & 38 & -14 & -24 & -6 & 57 & 19 & L/L & 72A & 55 & 14 & -41 & -52 & -29 & 60 & 9 & L/L \\
28A & 62 & 48 & -15 & -25 & -4 & 69 & 33 & L/L & 144J & 83 & 41 & -42 & -45 & -38 & 80 & 13 & L/L \\
36A & 42 & 26 & -15 & -31 & -1 & 53 & 22 & L/L & 135A & 82 & 39 & -44 & -55 & -32 & 77 & 18 & L/L \\
144T & 38 & 22 & -16 & -20 & -10 & 35 & 4 & L/L & 128A & 79 & 31 & -48 & -57 & -39 & 81 & 21 & L/L \\
60A & 58 & 42 & -16 & -24 & -10 & 61 & 14 & L/L & 144W & 92 & 42 & -51 & -55 & -43 & 92 & 14 & L/L \\
137B & 70 & 54 & -16 & -26 & -6 & 76 & 45 & L/L & 21B & 79 & 24 & -55 & -64 & -44 & 77 & 11 & L/L \\
43A & 43 & 27 & -17 & -23 & -9 & 46 & 11 & L/L & 58B & 96 & 20 & -76 & -80 & -71 & 96 & 10 & L/L \\
70A & 54 & 37 & -17 & -25 & -11 & 62 & 18 & L/L &  &  &  &  &  &  &  &  &  \\
143F & 52 & 35 & -17 & -25 & -8 & 67 & 20 & L/L &  &  &  &  &  &  &  &  &  \\
142A & 48 & 30 & -18 & -32 & -0 & 61 & 20 & L/L &  &  &  &  &  &  &  &  &  \\
84A & 46 & 28 & -18 & -29 & -6 & 66 & 20 & L/L &  &  &  &  &  &  &  &  &  \\
5A & 44 & 26 & -18 & -34 & -16 & 64 & 17 & L/L &  &  &  &  &  &  &  &  &  \\
90B & 73 & 55 & -19 & -23 & -11 & 71 & 17 & L/L &  &  &  &  &  &  &  &  &  \\
\bottomrule
\end{tabular}
\caption{The per-feature map for WALS-998 (part 2 of 2), continued.}

\end{table*}

\clearpage
\section{Additional Results}
\label{app:extra}
We explore various datasets that have different sizes, balanced and imbalanced value distributions, and slightly different response rates across runs. In Tables~\ref{tab:coverage-gb} and~\ref{tab:coverage-wals} we report the share of gold cells answered per run (the denominator for all main-text accuracies), and we consider this step highly important for estimating the quality of existing predictions alongside a) per-model class-sensitive scores in Table~\ref{tab:class-by-model}, b) the WALS-75 oracle counts of Appendix~\ref{sec:oracle} in Table~\ref{tab:oracle-wals75}, and c) paired NoRAG comparisons against the genealogical predictor on the very same cells in Table~\ref{tab:vs-geneal}.

\begin{table}[t]
\centering\small
\setlength{\tabcolsep}{4pt}
\begin{adjustbox}{max width=\columnwidth}
\begin{tabular}{lrrrr}
\toprule
Model & NoRAG & Stats-RAG & Sent-RAG & Grammar-RAG \\
\midrule
GPT-5.4 & 100.0 & 99.9 & 98.9 & 97.9 \\
Grok-4 (reasoning) & 100.0 & 100.0 & 100.0 & 99.4 \\
Grok-4 (non-reas.) & 99.9 & 100.0 & 98.7 & 95.6 \\
DeepSeek-V4-Pro & 99.8 & 99.9 & 97.9 & 97.3 \\
DeepSeek-V3.2 & 100.0 & 100.0 & 99.8 & 99.8 \\
Mistral-Large-3.2 & 100.0 & 99.9 & 96.9 & 97.8 \\
GPT-4o & 99.9 & 99.8 & 98.6 & 93.6 \\
Llama-3.3-70B & 96.5 & 99.8 & 92.2 & 91.0 \\
Phi-4 & 100.0 & 100.0 & 98.1 & 97.9 \\
GPT-5.4-nano & 99.9 & 100.0 & 99.9 & 99.7 \\
\bottomrule
\end{tabular}
\end{adjustbox}
\caption{Coverage on Grambank-75: the share (\%) of the $12{,}855$ gold cells for which each run returned a valid answer.}
\label{tab:coverage-gb}
\end{table}

\begin{table}[t]
\centering\small
\setlength{\tabcolsep}{4pt}
\begin{adjustbox}{max width=\columnwidth}
\begin{tabular}{lrrrr}
\toprule
& \multicolumn{3}{c}{WALS-75} & WALS-998 \\
Model & NoRAG & Stats & Sent & NoRAG \\
\midrule
GPT-5.4 & 100.0 & 100.0 & 100.0 & 100.0 \\
Grok-4 (reasoning) & 100.0 & 100.0 & 100.0 & 100.0 \\
Grok-4 (non-reas.) & 89.3 & 92.6 & 94.4 & 99.1 \\
DeepSeek-V4-Pro & 100.0 & 99.9 & 100.0 & 100.0 \\
DeepSeek-V3.2 & 99.8 & 100.0 & 100.0 & 100.0 \\
Mistral-Large-3.2 & 100.0 & 100.0 & 100.0 & 100.0 \\
GPT-4o & 100.0 & 100.0 & 100.0 & 100.0 \\
Llama-3.3-70B & 97.1 & 97.5 & 96.1 & 99.3 \\
Phi-4 & 100.0 & 100.0 & 100.0 & 100.0 \\
GPT-5.4-nano & 100.0 & 100.0 & 100.0 & 100.0 \\
\bottomrule
\end{tabular}
\end{adjustbox}
\caption{Coverage on WALS: the share (\%) of gold cells for which each run returned a
valid answer ($4{,}477$ cells on WALS-75, $59{,}887$ on WALS-998).}
\label{tab:coverage-wals}
\end{table}

\begin{table*}[t]
\centering\small
\setlength{\tabcolsep}{4pt}
\begin{tabular}{lrrr|rrr|rrr}
\toprule
& \multicolumn{3}{c|}{Grambank-75} & \multicolumn{3}{c|}{WALS-75} & \multicolumn{3}{c}{WALS-998} \\
Model & Acc. & Bal. & F1 & Acc. & Bal. & F1 & Acc. & Bal. & F1 \\
\midrule
GPT-5.4 & 81.8 & 67.2 & 65.8 & 68.7 & 54.5 & 49.1 & 58.2 & 35.2 & 31.0 \\
Grok-4 (reasoning) & 80.9 & 73.5 & 70.0 & 78.8 & 69.6 & 66.2 & 60.8 & 43.4 & 38.7 \\
Grok-4 (non-reas.) & 79.1 & 64.9 & 62.5 & 60.4 & 45.9 & 39.2 & 50.9 & 32.5 & 26.3 \\
DeepSeek-V4-Pro & 77.7 & 63.8 & 60.9 & 62.4 & 45.9 & 39.2 & 52.5 & 32.3 & 26.8 \\
DeepSeek-V3.2 & 77.8 & 63.6 & 61.1 & 60.1 & 44.7 & 38.1 & 48.6 & 30.5 & 25.3 \\
Mistral-Large-3.2 & 77.5 & 63.5 & 60.3 & 56.3 & 42.1 & 34.6 & 47.2 & 29.8 & 22.7 \\
GPT-4o & 79.9 & 65.4 & 63.5 & 63.8 & 49.3 & 43.9 & 51.2 & 33.0 & 27.1 \\
Llama-3.3-70B & 74.0 & 61.8 & 57.8 & 51.9 & 39.4 & 30.8 & 42.1 & 28.9 & 20.2 \\
Phi-4 & 71.8 & 57.5 & 52.8 & 50.9 & 38.4 & 31.0 & 42.5 & 27.5 & 20.1 \\
GPT-5.4-nano & 67.7 & 55.8 & 50.3 & 42.6 & 34.3 & 24.9 & 39.9 & 25.8 & 18.0 \\
\bottomrule
\end{tabular}
\caption{Class-sensitive metrics per model without context (NoRAG): accuracy over
answered cells, and the mean over features of balanced accuracy (mean recall per gold
class) and macro-F1, computed over the classes present in the gold data for each
feature. Features with a single gold class are excluded from the means.}
\label{tab:class-by-model}
\end{table*}

\begin{table}[t]
\centering\small
\setlength{\tabcolsep}{4pt}
\begin{adjustbox}{max width=\columnwidth}
\begin{tabular}{lrrrrr}
\toprule
Model & Conditions & $\geq 90$ & $\geq 85$ & $\geq 80$ & $100$ \\
\midrule
GPT-5.4 & 3 & 47 & 66 & 80 & 17 \\
Grok-4 (reasoning) & 3 & 73 & 91 & 106 & 22 \\
Grok-4 (non-reas.) & 3 & 47 & 58 & 71 & 20 \\
DeepSeek-V4-Pro & 3 & 36 & 56 & 66 & 16 \\
DeepSeek-V3.2 & 3 & 29 & 44 & 53 & 12 \\
Mistral-Large-3.2 & 3 & 25 & 42 & 52 & 9 \\
GPT-4o & 3 & 38 & 53 & 65 & 13 \\
Llama-3.3-70B & 3 & 18 & 27 & 36 & 10 \\
Phi-4 & 3 & 19 & 26 & 30 & 6 \\
GPT-5.4-nano & 3 & 18 & 25 & 35 & 8 \\
\midrule
Best single run & 1 & 62 & 77 & 96 & 18 \\
Oracle & 3 & 89 & 104 & 122 & 36 \\
\bottomrule
\end{tabular}
\end{adjustbox}
\caption{WALS-75 counterpart of Table~\ref{tab:oracle}: number of features (of $180$)
on which each model reaches the given accuracy at its best condition. The best single run is Grok-4 (reasoning) without
context.}
\label{tab:oracle-wals75}
\end{table}

\begin{table}[t]
\centering\small
\setlength{\tabcolsep}{3pt}
\begin{adjustbox}{max width=\columnwidth}
\begin{tabular}{@{}lrrr@{}}
\toprule
Model & Grambank-75 & WALS-75 & WALS-998 \\
\midrule
GPT-5.4 & $+1.1$ $[-0.5, 5.0]$ & $+0.6$ $[-5.0, 17.2]$ & $-8.6$ $[-9.8, -7.7]$ \\
Grok-4 (reas.) & $+0.2$ $[-2.1, 4.1]$ & \textbf{\boldmath$+10.7$ $[6.3, 24.4]$} & $-6.0$ $[-7.7, -4.6]$ \\
Grok-4 (non-reas.) & $-1.7$ $[-4.0, 2.8]$ & $-7.8$ $[-14.0, 9.8]$ & $-15.9$ $[-16.9, -14.8]$ \\
DeepSeek-V4-Pro & $-3.1$ $[-5.1, 1.3]$ & $-5.7$ $[-10.9, 10.2]$ & $-14.3$ $[-15.4, -13.1]$ \\
DeepSeek-V3.2 & $-3.0$ $[-6.7, 0.6]$ & $-7.9$ $[-13.1, 7.3]$ & $-18.2$ $[-19.2, -16.9]$ \\
Mistral-Large-3.2 & $-3.2$ $[-5.1, 0.6]$ & $-11.8$ $[-17.1, 3.3]$ & $-19.6$ $[-20.7, -18.4]$ \\
GPT-4o & $-0.8$ $[-3.0, 2.5]$ & $-4.3$ $[-9.0, 10.1]$ & $-15.6$ $[-16.7, -14.6]$ \\
Llama-3.3-70B & $-6.7$ $[-10.7, -2.9]$ & $-16.4$ $[-21.0, -3.1]$ & $-24.7$ $[-25.8, -23.7]$ \\
Phi-4 & $-9.0$ $[-11.5, -5.7]$ & $-17.2$ $[-22.4, -1.2]$ & $-24.3$ $[-26.0, -22.3]$ \\
GPT-5.4-nano & $-13.0$ $[-16.6, -8.2]$ & $-25.4$ $[-31.4, -7.5]$ & $-26.9$ $[-28.3, -24.8]$ \\
\bottomrule
\end{tabular}
\end{adjustbox}
\caption{NoRAG accuracy of each model minus the genealogical predictor, in points, on the cells the model answered, with family-bootstrap $95\%$ intervals. Bold: interval above zero. The predictor scores $80.8\%$, $68.1\%$ and $66.8\%$ over all cells.}
\label{tab:vs-geneal}
\end{table}

\subsection{Answer granularity and linguistic domain}
\label{sec:lift}
\begin{figure}[t]
\centering
\includegraphics[width=\columnwidth]{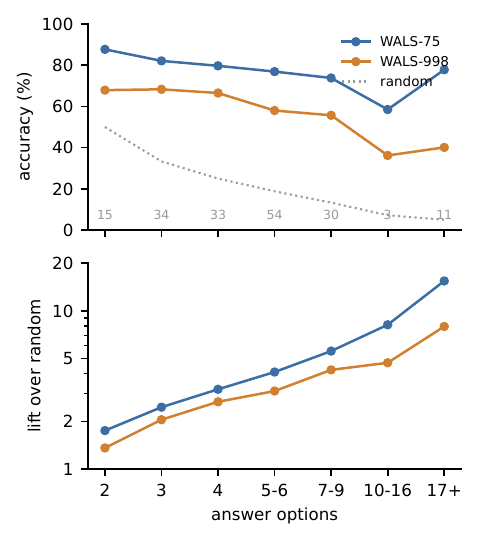}
\caption{Accuracy of the best single model, Grok-4 (reasoning) without context
(top), and its lift over the random baseline (bottom, log scale) on WALS, by
number of answer options, pooled over the cells in each bin. Grey numbers:
WALS-75 features per bin. WALS-998 is lower throughout, reflecting its far
larger and more diverse language set.}
\label{fig:lift}
\end{figure}

WALS items have from $2$ to $28$ options, so raw accuracy alone can understate multi-class skill. One way to approach this question is to check the amount of gain over the $1/k$ uniform baseline across option-count bins, as shown in Figure~\ref{fig:lift} for our strongest single run (Grok-4 reasoning under NoRAG): mean accuracy falls as $k$ grows, yet $1/k$ falls much faster, so lift over random climbs from $1.8\times$ on binary items to $15.4\times$ at $\geq 17$ options on WALS-75 (and from $1.4\times$ to $7.9\times$ on WALS-998). Even so, the $\geq 17$-option bin on WALS-75 has only eleven features (median three coded languages) and lift rises mechanically as $1/k$ shrinks, so lift is one we cannot rely upon to draw safe conclusions about a model's typological knowledge compared with margin over the base rate (Section~\ref{sec:trustmap}).

In Table~\ref{tab:domain} we split WALS-75 by WALS chapter domain, where the results show some differences due to the nature of the grammatical areas even though pooled models stay below the base rate in every single domain. Specifically, pooled runs come closest to the base rate on a) morphology, b) phonology and c) word order, and lag furthest behind on complex sentences, lexicon, and a negation-and-other group (median nine coded languages per feature). On single-run scores, Grok-4 (reasoning) peaks on word order ($86.3\%$) and lexicon ($84.7\%$).

\begin{table}[t]
\centering\footnotesize
\setlength{\tabcolsep}{3pt}
\begin{adjustbox}{max width=\columnwidth}
\begin{tabular}{lrrrrrrr}
\toprule
Domain & Feat. & Lang. & Base & Pooled & Margin & Best & High \\
\midrule
Phonology & 19 & 28 & 68.1 & 65.5 & -2.6 & 80.0 & 3 \\
Morphology & 12 & 21 & 56.5 & 55.5 & -1.0 & 65.6 & 4 \\
Nominal cat. and syntax & 36 & 26 & 61.0 & 56.0 & -4.9 & 73.1 & 9 \\
Verbal categories & 17 & 28 & 67.0 & 60.5 & -6.5 & 75.8 & 2 \\
Word order & 22 & 38 & 74.4 & 70.8 & -3.6 & 86.3 & 7 \\
Simple clauses & 26 & 26 & 68.8 & 61.3 & -7.6 & 80.1 & 1 \\
Complex sentences & 7 & 20 & 57.1 & 41.5 & -15.7 & 68.8 & 1 \\
Lexicon & 12 & 20 & 82.7 & 64.0 & -18.7 & 84.7 & 1 \\
Negation order, other & 29 & 9 & 73.7 & 38.5 & -35.2 & 79.6 & 0 \\
\bottomrule
\end{tabular}
\end{adjustbox}
\caption{WALS-75 by linguistic domain (WALS chapter groups, by chapter number; the last
group collects chapters $139$ and above, mostly the negation word-order features).
\emph{Lang.}: median number of coded languages per feature. \emph{Base}, \emph{Pooled}
and \emph{Margin}: mean base rate, pooled accuracy and margin over the features.
\emph{Best}: mean per-feature accuracy of the best single run, Grok-4 (reasoning)
without context. \emph{High}: features in the high margin band.}
\label{tab:domain}
\end{table}

\clearpage
\section{Does Any Model Dominate?}
\label{sec:oracle}
In Table~\ref{tab:oracle} we count how many Grambank features each model answers at high accuracy under its best condition per feature, where the obtained results provide evidence that can reveal the ceiling available from model selection. With GPT-5.4 we get at least $90\%$ on $76$ features, with Grok-4 (reasoning) we get at least $80\%$ on $138$, and with the best single run (Grok-4 reasoning under Grammar-RAG) we get $90\%$ on $60$. An oracle choosing the best model and condition on every feature reaches $80\%$ on $158$ features ($81.0\%$ of all features), $90\%$ on $94$ ($48.2\%$), and $100\%$ on only $15$ ($7.7\%$), and on WALS-75 it reaches $90\%$ on $89$ of the $180$ features (Table~\ref{tab:oracle-wals75}).

Gold-informed ceilings are not usable pipelines. Many factors play a role on the decision of which model to choose in practice, where a selector must pick per feature on coded families and apply that choice to uncoded families. We test this with two folds of whole language families (right of Table~\ref{tab:oracle}, where we pick each feature's best condition on one fold and score on the other in both directions), and the results seem to indicate that the model is unable to transfer feature-level condition choices across lineages: held-out accuracy moves by $-0.3$ to $+0.8$ points on the seven strongest models ($+2.2$ to $+2.6$ on the three weakest), falls up to $0.3$ points below the best fixed condition on three models in WALS-75 (where one fold is wholly Indo-European), and drops $4.1$ points below the best single run for a joint model-and-condition selector ($+0.2$ on Grambank-75), confirming that a big question with respect to these systems is their ability to generalize per-feature choices across families.

\begin{table*}[t]
\centering\small
\setlength{\tabcolsep}{4pt}
\begin{adjustbox}{max width=\textwidth}
\begin{tabular}{lrrrr|rr|rr}
\toprule
& \multicolumn{4}{c|}{Grambank-75 features at accuracy} & \multicolumn{2}{c|}{Held-out selector, Grambank-75} & \multicolumn{2}{c}{Held-out selector, WALS-75} \\
Model & $\geq 90$ & $\geq 85$ & $\geq 80$ & $100$ & best fixed & gain & best fixed & gain \\
\midrule
GPT-5.4 & 76 & 107 & 133 & 8 & 82.2 & +0.2 & 68.8 & -0.0 \\
Grok-4 (reasoning) & 71 & 110 & 138 & 10 & 82.5 & -0.3 & 78.8 & -0.2 \\
Grok-4 (non-reas.) & 62 & 95 & 122 & 8 & 79.3 & +0.6 & 62.2 & +0.5 \\
DeepSeek-V4-Pro & 69 & 94 & 128 & 8 & 79.6 & +0.7 & 63.0 & +1.6 \\
DeepSeek-V3.2 & 61 & 96 & 121 & 8 & 79.6 & +0.0 & 60.6 & +0.2 \\
Mistral-Large-3.2 & 58 & 97 & 120 & 9 & 79.1 & +0.2 & 57.0 & +0.8 \\
GPT-4o & 66 & 97 & 128 & 9 & 79.9 & +0.8 & 64.4 & -0.3 \\
Llama-3.3-70B & 55 & 87 & 114 & 6 & 74.9 & +2.6 & 51.9 & +0.7 \\
Phi-4 & 47 & 78 & 104 & 6 & 73.9 & +2.3 & 50.9 & +1.1 \\
GPT-5.4-nano & 52 & 71 & 102 & 5 & 72.9 & +2.2 & 45.1 & +2.5 \\
\midrule
Best single run & 60 & 90 & 126 & 6 & \multicolumn{4}{l}{} \\
Oracle (best model and condition per feature) & 94 & 133 & 158 & 15 & \multicolumn{4}{l}{} \\
Joint selector over model and condition & & & & & 82.5 & +0.2 & 78.8 & -4.1 \\
\bottomrule
\end{tabular}
\end{adjustbox}
\caption{Left: Grambank-75 features (of $195$) on which each model reaches the given
accuracy with its best condition per feature; the best single run is Grok-4 (reasoning)
with Grammar-RAG; the oracle takes the best model and condition per feature. Both use
the gold values and are upper bounds. Right: a selector that chooses the condition per
feature on one fold of whole families and is scored on the other, both ways;
\emph{best fixed} is the model's best single condition on the same held-out cells,
\emph{gain} the selector's advantage over it, in points. The joint selector chooses
model and condition together and is compared with the best single run.}
\label{tab:oracle}
\end{table*}

\section{Grammar-RAG: Context Types and the Rebuilt Condition}
\label{app:rag}
In Table~\ref{tab:rag-context} we split Grammar-RAG on Grambank-75 by retrieved text category as defined in Section~\ref{sec:conditions}, since it is important to consider the factors that might contribute to the different gains across passages. Even when zero passages are retrieved, some models seem to be sensitive to changes that should not affect their answers. On those empty cells, GPT-5.4-nano gains $+8.9$ points ($95\%$ interval $4.6$ to $11.7$, where an October 2026 rerun is paired with spring NoRAG in Appendix~\ref{app:models}), whereas Grok-4 (non-reasoning) loses $5.8$ points ($-10.1$ to $-3.9$). Pooled across all ten models, clean passages add $+1.0$ point ($0.2$ to $2.0$), noisy passages yield $-0.8$ ($-1.5$ to $0.2$), and the empty notice yields $+0.4$ ($-1.3$ to $1.2$), with Grok-4 (reasoning), Mistral-Large-3.2, DeepSeek-V3.2 and Phi-4 up by $1.8$ to $2.7$ points on clean text. By contrast, GPT-4o and Grok-4 (non-reasoning) drop by $2.1$ and $2.9$ points there.

For Grammar-RAG-v3 in November 2026 across the $17$ Grambank-75 languages ($9$ in WALS-75) with a full grammar ($26$ modern, open-access or public-domain books, $3.7$ million words), we re-examine traditional resources and their potential to serve as high-quality datasets after applying a series of basic preprocessing steps to clean the dataset of boilerplate, scan errors, object-language-only chunks, Wikipedia, DReaM, WALS pages, and any chunk naming WALS, Grambank or their editors. Candidate chunks must share a query keyword and are ranked by cosine similarity to the feature text as described in Appendix~\ref{app:models}, while cells with no match ($1\%$ of Grambank and $2\%$ of WALS) get the plain NoRAG prompt. Every other prompt adds one sentence to state that silence in the passages is not evidence of absence. That single caveat matters: in a $357$-cell dry run on two languages with GPT-5.4-nano without it, $108$ of $119$ altered answers switched from present to absent, which shows how low-level heuristics that should not play a role in solving the task can skew coding.

In Table~\ref{tab:rag-v3}, for all the datasets we report the baseline performance where the NoRAG reference is collected on the same days and languages as Grammar-RAG-v3, so model updates since spring do not enter. On the $17$ Grambank languages, pooled accuracy climbs from $76.6\%$ to $78.3\%$, or $1.6$ points ($0.7$ to $2.5$) above original Grammar-RAG on those cells: nine models gain between $+0.5$ points on Grok-4 (non-reasoning) and $+4.5$ on GPT-5.4-nano, whereas only GPT-4o loses ($-1.1$). Five checkpoints clear zero on the $95\%$ interval, namely GPT-5.4-nano, Phi-4, Grok-4 (reasoning), DeepSeek-V4-Pro and Mistral-Large-3.2. Across the $9$ WALS-75 languages, the results show some differences due to the nature of the corpora: seven models gain (up to $6.9$ points on Grok-4 non-reasoning), whereas Phi-4 loses $3.0$ and Grok-4 (reasoning) and GPT-4o lose $2.6$ each. Between spring and November, NoRAG itself moved by just $+0.2$ points pooled on Grambank ($0.0$ to $0.5$, at most $0.7$ on any model) and $-0.1$ ($-0.4$ to $0.2$) on WALS-75, though GPT-5.4 and Grok-4 (reasoning) each lost roughly $2$ points there (which is why the same-day reference matters for single models), consistent with spring and November NoRAG runs of GPT-5.4 and DeepSeek-V3.2 within $0.2$ points over roughly $5{,}000$ cells (Appendix~\ref{app:robust}). If each feature is credited to the condition with the highest pooled score across the ten models (four conditions on Grambank-75, three on WALS-75), we see the same spread as in Table~\ref{tab:paired}: on Grambank-75 NoRAG wins $42$ of $195$ features outright, Stats-RAG $56$, Sent-RAG $49$ and Grammar-RAG $44$ ($4$ ties), and on WALS-75 NoRAG wins $58$ of $180$, Stats-RAG $59$ and Sent-RAG $57$ ($6$ ties).

\begin{table*}[t]
\centering\small
\setlength{\tabcolsep}{4pt}
\begin{adjustbox}{max width=\textwidth}
\begin{tabular}{lccc|cc}
\toprule
& \multicolumn{3}{c|}{Grambank-75} & \multicolumn{2}{c}{WALS-75} \\
Model & Stats & Sent & Gram & Stats & Sent \\
\midrule
GPT-5.4 & \textbf{-1.0 [-1.8, -0.6]} & +0.3 [-0.1, +0.9] & +0.2 [-0.9, +0.8] & +0.1 [-1.2, +0.8] & -0.6 [-2.3, +0.1] \\
Grok-4 (reasoning) & -0.3 [-1.2, +0.6] & \textbf{+1.3 [+0.8, +2.1]} & \textbf{+1.6 [+1.0, +2.4]} & \textbf{-4.2 [-5.1, -1.6]} & -0.6 [-1.9, +0.4] \\
Grok-4 (non-reas.) & -0.3 [-1.1, +0.7] & +0.3 [-0.4, +0.8] & \textbf{-3.6 [-5.4, -2.5]} & +1.7 [-1.3, +2.6] & +1.7 [-0.9, +2.5] \\
DeepSeek-V4-Pro & +0.7 [-1.5, +1.8] & \textbf{+1.5 [+0.5, +2.0]} & +0.7 [-1.2, +1.5] & +0.2 [-1.8, +1.1] & +0.6 [-1.0, +1.6] \\
DeepSeek-V3.2 & +0.3 [-1.4, +1.4] & \textbf{+1.8 [+0.9, +3.3]} & +1.0 [-0.0, +2.2] & -0.3 [-1.5, +0.9] & +0.4 [-1.2, +1.3] \\
Mistral-Large-3.2 & +0.7 [-0.8, +1.3] & +0.9 [-0.2, +1.5] & \textbf{+1.5 [+0.0, +2.1]} & +0.7 [-1.1, +1.4] & \textbf{-0.8 [-2.0, -0.3]} \\
GPT-4o & \textbf{-1.5 [-2.8, -0.6]} & -0.6 [-1.8, +0.2] & \textbf{-2.5 [-4.5, -1.6]} & +0.6 [-0.1, +0.9] & +0.2 [-0.8, +0.7] \\
Llama-3.3-70B & +0.8 [-1.1, +3.4] & +0.1 [-1.5, +1.3] & +0.2 [-1.3, +2.0] & -0.6 [-1.0, +0.6] & +0.2 [-0.3, +1.6] \\
Phi-4 & \textbf{+2.1 [+0.6, +3.7]} & \textbf{+1.6 [+0.9, +3.1]} & +1.3 [-0.3, +2.5] & -1.2 [-2.2, +0.6] & +0.0 [-0.5, +0.7] \\
GPT-5.4-nano & \textbf{+5.2 [+3.0, +8.0]} & \textbf{+3.3 [+1.8, +6.5]} & \textbf{+4.1 [+2.7, +6.5]} & +2.4 [-0.5, +3.3] & +1.4 [-0.3, +3.0] \\
\bottomrule
\end{tabular}
\end{adjustbox}
\caption{Effect of each retrieval condition, as the difference in accuracy from NoRAG
(percentage points) on the cells answered in both runs, with its $95\%$ family-block
bootstrap interval. Bold: the interval excludes zero.}
\label{tab:paired}
\end{table*}

\begin{table*}[t]
\centering\small
\setlength{\tabcolsep}{5pt}
\begin{adjustbox}{max width=\textwidth}
\begin{tabular}{lcccc}
\toprule
Model & All & Empty & Noisy & Clean \\
\midrule
GPT-5.4 & +0.2 [-0.9, +0.8] & -0.1 [-1.1, +2.4] & -0.8 [-2.0, +0.2] & +0.7 [-0.9, +1.3] \\
Grok-4 (reasoning) & \textbf{+1.6 [+1.0, +2.4]} & -0.5 [-2.4, +0.8] & \textbf{+1.2 [+0.4, +2.7]} & \textbf{+2.3 [+1.7, +4.6]} \\
Grok-4 (non-reas.) & \textbf{-3.6 [-5.4, -2.5]} & \textbf{-5.8 [-10.1, -3.9]} & \textbf{-3.9 [-7.5, -0.3]} & \textbf{-2.9 [-4.1, -0.6]} \\
DeepSeek-V4-Pro & +0.7 [-1.2, +1.5] & +0.1 [-2.0, +1.6] & -1.3 [-3.2, +0.3] & +1.7 [-0.3, +2.7] \\
DeepSeek-V3.2 & +1.0 [-0.0, +2.2] & +0.0 [-2.0, +1.3] & -0.1 [-1.6, +1.1] & \textbf{+1.8 [+0.9, +4.2]} \\
Mistral-Large-3.2 & \textbf{+1.5 [+0.0, +2.1]} & +0.2 [-1.5, +1.2] & -0.7 [-2.5, +0.4] & \textbf{+2.7 [+1.4, +3.5]} \\
GPT-4o & \textbf{-2.5 [-4.5, -1.6]} & -3.0 [-5.1, +0.4] & \textbf{-3.5 [-6.1, -2.1]} & \textbf{-2.1 [-5.1, -1.0]} \\
Llama-3.3-70B & +0.2 [-1.3, +2.0] & +1.2 [-2.4, +4.4] & -0.7 [-2.3, +3.3] & +0.3 [-2.1, +2.0] \\
Phi-4 & +1.3 [-0.3, +2.5] & +2.0 [-1.0, +4.4] & -0.8 [-3.1, +1.7] & \textbf{+2.0 [+1.0, +3.6]} \\
GPT-5.4-nano & \textbf{+4.1 [+2.7, +6.5]} & \textbf{+8.9 [+4.6, +11.7]} & \textbf{+2.1 [+0.6, +3.8]} & \textbf{+3.5 [+1.7, +6.8]} \\
Pooled (10 models) & +0.5 [-0.5, +1.1] & +0.4 [-1.3, +1.2] & -0.8 [-1.5, +0.2] & \textbf{+1.0 [+0.2, +2.0]} \\
\bottomrule
\end{tabular}
\end{adjustbox}
\caption{Grambank-75: effect of Grammar-RAG as the difference in accuracy from NoRAG (percentage
points) on the cells answered in both runs, split by the context the model actually received.
\emph{Empty}: the message that no grammar description is available. \emph{Noisy}: passages with
library or scanning boilerplate or with fewer than $10\%$ common English words. \emph{Clean}: the rest.
Intervals are $95\%$ family-block bootstrap intervals. Bold: the interval excludes zero. The pooled row
treats the cells of all complete runs as one sample ($124{,}211$ cells, of which
$21{,}062$ empty, $29{,}646$ noisy and $73{,}503$ clean).}
\label{tab:rag-context}
\end{table*}

\begin{table}[t]
\centering\small
\setlength{\tabcolsep}{3pt}
\begin{adjustbox}{max width=\columnwidth}
\begin{tabular}{lrrrrrr}
\toprule
 & \multicolumn{3}{c}{Grambank ($17$ lang.)} & \multicolumn{3}{c}{WALS-75 ($9$ lang.)} \\
\cmidrule(lr){2-4}\cmidrule(lr){5-7}
Model & Acc. & $\Delta$ & $95\%$ CI & Acc. & $\Delta$ & $95\%$ CI \\
\midrule
GPT-5.4 & $82.2$ & $+1.0$ & $[-0.7, 2.6]$ & $64.6$ & $+0.3$ & $[-3.8, 5.7]$ \\
Grok-4 (reas.) & $82.5$ & $+2.4$ & $[0.9, 4.2]$ & $71.1$ & $-2.6$ & $[-4.7, -0.4]$ \\
Grok-4 (non-reas.) & $78.8$ & $+0.5$ & $[-0.7, 1.8]$ & $62.7$ & $+6.9$ & $[4.0, 9.4]$ \\
DeepSeek-V4-Pro & $79.5$ & $+2.3$ & $[0.4, 4.2]$ & $61.4$ & $+2.2$ & $[-1.5, 6.3]$ \\
DeepSeek-V3.2 & $80.0$ & $+1.2$ & $[-0.2, 2.8]$ & $59.2$ & $+1.5$ & $[-0.1, 3.4]$ \\
Mistral-Large-3.2 & $78.9$ & $+1.9$ & $[0.5, 3.2]$ & $57.8$ & $+3.7$ & $[1.3, 6.8]$ \\
GPT-4o & $78.6$ & $-1.1$ & $[-2.7, 0.7]$ & $59.0$ & $-2.6$ & $[-5.3, 0.4]$ \\
Llama-3.3-70B & $75.6$ & $+1.1$ & $[-0.6, 3.0]$ & $51.1$ & $+0.1$ & $[-2.3, 3.6]$ \\
Phi-4 & $74.0$ & $+3.1$ & $[0.8, 5.3]$ & $48.3$ & $-3.0$ & $[-6.6, 0.5]$ \\
GPT-5.4-nano & $72.6$ & $+4.5$ & $[2.4, 6.8]$ & $44.7$ & $+3.8$ & $[1.1, 7.7]$ \\
\midrule
Pooled & $78.3$ & $+1.7$ & $[0.6, 3.1]$ & $58.0$ & $+1.0$ & $[-0.2, 2.8]$ \\
\midrule
NoRAG drift & $76.6$ & $+0.2$ & $[0.0, 0.5]$ & $57.1$ & $-0.1$ & $[-0.4, 0.2]$ \\
\midrule
GPT-6.2 Astra & $81.9$ & $+1.0$ & $[0.3, 1.6]$ & $83.5$ & $-0.8$ & $[-1.8, 0.3]$ \\
\bottomrule
\end{tabular}
\end{adjustbox}
\caption{Grammar-RAG rebuilt from descriptive grammars only, on the languages with a usable grammar. Acc.\ is the accuracy with the retrieved passages, $\Delta$ the paired difference in points from a NoRAG run made on the same days, on the cells answered in both runs. The last row is that NoRAG run minus the spring NoRAG run, pooled over the ten models (Acc.\ is the November accuracy). GPT-6.2 Astra was run later, against its own NoRAG run of the same days, and is not in the pooled row. Intervals resample languages ($2{,}000$ draws), since the $17$ languages come from only five families.}
\label{tab:rag-v3}
\end{table}

\section{Prompt and Repeat Robustness}
\label{app:robust}
In November 2026 we ran GPT-5.4 and DeepSeek-V3.2 again under NoRAG across all $75$ languages on the $76$ Grambank-75 features whose pooled margin lies within three points of a band cutoff. Specifically, we test three prompt versions twice per model, namely a) the original prompt and b) two rewordings that keep the feature text and answer schema fixed and change only the extra instructions (one earlier rewording was dropped because Azure's content filter blocked roughly half of DeepSeek-V3.2's calls as a jailbreak attempt). Table~\ref{tab:robust} reports the scores: we observe that the model's output is robust to variations in its overall accuracy across the $76$ features, with repeated calls returning the same value in $97.6$ to $99.0\%$ of cells ($88.5$ to $94.5\%$ across rewordings) and overall accuracy shifting by at most $0.3$ points between calls and $0.4$ between wordings (except on the second wording, which lowers DeepSeek-V3.2 by $2.2$ points, $95\%$ interval $0.9$ to $3.6$). Per feature, however, there are different ways one might make the model sensitive to such wording changes: single-model feature accuracy moves by $0.7$ to $1.2$ points on average between calls and $2.0$ to $4.4$ points between wordings, which shifts the band on $5$--$13$ and $15$--$30$ of the $76$ features (or $6$--$14$ and $17$--$31$ in our $40$-run pooled map if every run moved like one of these models), while the original prompt matches spring NoRAG within $+0.1$ ($-0.6$ to $0.6$, GPT-5.4) and $-0.1$ ($-0.9$ to $0.6$, DeepSeek-V3.2).

\begin{table}[t]
\centering\small
\setlength{\tabcolsep}{3pt}
\begin{adjustbox}{max width=\columnwidth}
\begin{tabular}{@{}llrrrrrr@{}}
\toprule
 & & \multicolumn{2}{c}{Accuracy} & \multicolumn{2}{c}{Agreement} & \multicolumn{2}{c}{Bands changed} \\
\cmidrule(lr){3-4}\cmidrule(lr){5-6}\cmidrule(lr){7-8}
Model & Prompt & 1st & 2nd & repeat & orig. & repeat & orig. \\
\midrule
GPT-5.4 & original & $81.4$ & $81.5$ & $99.0$ & -- & $7$ & -- \\
 & wording 2 & $81.7$ & $81.4$ & $98.3$ & $94.5$ & $5$ & $15$ \\
 & wording 3 & $81.4$ & $81.3$ & $98.3$ & $94.5$ & $8$ & $20$ \\
 & spring run & $81.3$ & & & & & $11$ \\
\midrule
DeepSeek-V3.2 & original & $77.2$ & $77.3$ & $97.6$ & -- & $12$ & -- \\
 & wording 2 & $75.0$ & $74.9$ & $97.3$ & $88.5$ & $10$ & $30$ \\
 & wording 3 & $77.7$ & $77.5$ & $97.6$ & $92.7$ & $13$ & $24$ \\
 & spring run & $77.3$ & & & & & $13$ \\
\bottomrule
\end{tabular}
\end{adjustbox}
\caption{Prompt and repeat robustness on the $76$ Grambank-75 features whose margin lies within three points of a band boundary ($75$ languages, about $5{,}000$ cells per run, NoRAG, November 2026). Accuracy of the first and second call, percentage of identical answers between the two calls and between the first call and the original wording, and the number of the $76$ features whose per-model band changes. The spring run is the original wording as used in the main results. Its last column compares it with the first November call.}
\label{tab:robust}
\end{table}

\section{A Newer Model: GPT-6.2 Astra}
\label{app:astra}
Following the 17 November 2026 release of GPT-6.2 Astra \citep{microsoft2026gpt62} after our main study, we present a series of experiments where the datasets used for our ten primary models (all three NoRAG sets plus Grammar-RAG-v3 in Appendix~\ref{app:rag}) were run in late November 2026 on Microsoft Foundry with the same prompts and harness (reported only here and in Section~\ref{sec:astra}, outside the pooled maps and oracle): unlike the ten primary models, GPT-6.2 Astra fixes temperature at its default of $1$ and counts internal reasoning tokens against the output cap, so after the $200$-token cap left $30.5\%$ of reached WALS-998 cells, $14.7\%$ of WALS-75 cells and $5.0\%$ of Grambank-75 cells blank we re-queried those cells and the unreached Grambank-75 cells at an $8{,}000$-token cap to obtain one completion on all $81{,}236$ cells.

\begin{table*}[t]
\centering\small
\setlength{\tabcolsep}{4pt}
\begin{adjustbox}{max width=\textwidth}
\begin{tabular}{lrrrrrrrrrr}
\toprule
 & \multicolumn{3}{c}{GPT-6.2 Astra} & & & \multicolumn{2}{c}{Ten models, NoRAG} & \multicolumn{3}{c}{Features (GPT-6.2 Astra)} \\
\cmidrule(lr){2-4}\cmidrule(lr){7-8}\cmidrule(lr){9-11}
Set & Acc. & Bal. & F1 & Relatives & $\Delta$ [$95\%$ CI] & best & mean & margin $\geq 10$ & over rel. & under rel. \\
\midrule
Grambank-75 & $81.6$ & $73.8$ & $70.9$ & $80.8$ & $+0.9$ $[-0.7, 6.5]$ & $81.8$ & $76.8$ & $62$ of $195$ & $84$ & $51$ \\
WALS-75 & $84.3$ & $76.4$ & $74.0$ & $68.1$ & $+16.2$ $[11.9, 28.5]$ & $78.8$ & $59.6$ & $109$ of $180$ & $133$ & $21$ \\
WALS-998 & $74.1$ & $56.8$ & $53.5$ & $66.8$ & $+7.3$ $[6.3, 8.3]$ & $60.8$ & $49.4$ & $127$ of $190$ & $135$ & $23$ \\
\bottomrule
\end{tabular}
\end{adjustbox}
\caption{GPT-6.2 Astra without context, run in November 2026 and not included in the pooled scores. Acc.: accuracy over all gold cells. Bal.\ and F1: balanced accuracy and macro-F1 as in Table~\ref{tab:class-by-model}. Relatives: the genealogical predictor. $\Delta$: accuracy minus the genealogical predictor, in points, with its family-bootstrap interval. Best and mean: the ten models of the main study without context. Margin $\geq 10$: features on which the model is at least ten points above the majority value. Over and under rel.: features on which it is at least three points above or below the genealogical predictor.}
\label{tab:astra}
\end{table*}

\paragraph{Results.} WALS-998 shows a substantial jump (Table~\ref{tab:astra}). Specifically, the results show a consistent and substantial performance gap between GPT-6.2 Astra and both the genealogical baseline ($+7.3$ points) and our strongest primary model ($+13.4$ points, macro-F1 $53.5$ vs.\ $38.7$ on Grok-4 reasoning), where GPT-6.2 Astra answers $50.2\%$ of genealogy's $19{,}880$ errors right (vs.\ $37.5\%$ on Grok-4 reasoning and $31.0\%$ on GPT-5.4), reaches $71.0\%$ vs.\ $58.3\%$ on the $94$ single-language families, and clears the majority value by $\geq 10$ points on $127$ of $190$ features (vs.\ $60$ and $35$). At the same time, the remaining errors are far from uniform: median per-language accuracy is $74\%$, yet $93$ of the $998$ languages remain below $60\%$ and $63$ features stay under $65\%$ whereas $18$ reach $90\%$. Across all cells, GPT-6.2 Astra and genealogy agree $67.2\%$ of the time ($85.6\%$ right), and when they disagree the model is right on $50.7\%$ against $28.5\%$ for genealogy.

On Grambank-75, on the other hand, we get comparable performance across the balanced datasets, which seems to show that the WALS gain does not carry over to Grambank: GPT-6.2 Astra reaches $81.6\%$ vs.\ $81.8\%$ for GPT-5.4 and $80.8\%$ for genealogy (macro-F1 $70.9$ vs.\ $70.0$ on Grok-4 reasoning, and $\geq 10$-point margins on $62$ of $195$ features vs.\ $63$ and $49$), while in Grammar-RAG-v3 against same-day NoRAG it gains $1.0$ point on the $17$ Grambank languages ($0.3$ to $1.6$) and moves by $-0.8$ on the $9$ WALS-75 languages ($-1.8$ to $0.3$, Table~\ref{tab:rag-v3}).

\paragraph{Paired WALS and Grambank wordings.} Paired cross-database items isolate wording effects. On the shared languages in Table~\ref{tab:astra-wordings} where one grammatical property is queried once as a multi-option WALS item and once as binary Grambank items, GPT-6.2 Astra ranks first under WALS ($+3.7$ points over Grok-4 reasoning) yet third under Grambank ($-2.6$ behind GPT-5.4). Still, it remains open to what extent these gains reflect the reasoning ability of the systems, and to what extent they are influenced by other factors such as direct memorisation of WALS tables (public online for over a decade, whereas Grambank was released in 2023) or differences in multiple-choice handling, given that our setup cannot separate the two and several feature mappings between the two databases are only approximate.

\begin{table}[t]
\centering\small
\begin{adjustbox}{max width=\columnwidth}
\begin{tabular}{lrr}
\toprule
Model & WALS wording & Grambank wording \\
\midrule
GPT-6.2 Astra & $85.5$ & $83.3$ \\
\midrule
GPT-5.4 & $75.4$ & $85.9$ \\
Grok-4 (reasoning) & $81.8$ & $85.5$ \\
Grok-4 (non-reas.) & $69.3$ & $82.9$ \\
DeepSeek-V4-Pro & $71.8$ & $79.8$ \\
DeepSeek-V3.2 & $68.4$ & $81.7$ \\
Mistral-Large-3.2 & $67.3$ & $79.7$ \\
GPT-4o & $73.4$ & $82.7$ \\
Llama-3.3-70B & $63.1$ & $77.5$ \\
Phi-4 & $60.5$ & $74.4$ \\
GPT-5.4-nano & $46.3$ & $68.0$ \\
\midrule
Related languages & $65.7$ & $78.4$ \\
\bottomrule
\end{tabular}
\end{adjustbox}
\caption{The same grammatical facts asked in two wordings, without context: accuracy on the $48$ WALS features that correspond to $68$ Grambank features, for the $35$ languages in both evaluation sets ($1{,}337$ and $2{,}181$ cells). The two columns differ in difficulty, because the Grambank questions are binary, so models are compared within a column.}
\label{tab:astra-wordings}
\end{table}

\section{Whole Grammars in Context}
\label{app:wholebook}
\paragraph{Languages and sources.} To test full-document reading, we selected three Grambank-75 languages with complete digitisable reference grammars: for Chukchi and Apurin\~a we used the exact volumes cited by the Grambank coders \citep{dunn1999chukchi,facundes2000apurina}, and for Welsh (where the coder used an earlier edition of \citealp{king2015welsh}) we supplied \citet{king2015welsh} together with \citet{borsley2007welsh}. Gold values match Grambank-75 and Grambank release 1.0.3 across $523$ coded cells ($155$ for Apurin\~a, $195$ for Chukchi and $173$ for Welsh). On the other hand, one prompt carries roughly $266{,}000$ OpenAI tokens on Chukchi, $284{,}000$ on Apurin\~a and $459{,}000$ across both Welsh books, so due to the limited input budgets of GPT-5.4-nano ($272{,}000$ tokens) and Grok-4 reasoning ($262{,}144$) we dropped text appendices and bibliographies for those two models and passed King's volume alone on Welsh.

\paragraph{Prompt and settings.} In this experiment, we present an extensive series of controlled experiments where pre-trained language models receive the full grammar plus one Grambank feature definition and coding procedure and return JSON with a) evidence type (stated, shown by examples, absent from sources, or general knowledge), b) source location, c) a quote up to $60$ words, d) explanation, e) value and f) confidence: after a first value-before-explanation GPT-5.4 run contradicted its own explanation on four cells, all later runs placed the explanation first, and provider prefix caching billed $96$--$99\%$ of input tokens at cached rates. Across our 28 November to 1 December 2026 runs on Microsoft Foundry and the Anthropic API, it is important to consider the factors that might contribute to provider setting differences: GPT-5.4, GPT-5.4-nano and Grok-4 (reasoning) ran at temperature $0.1$ with caps of $1{,}500$, $1{,}500$ and $8{,}000$ tokens, whereas GPT-6.2 Astra (Appendix~\ref{app:astra}), Claude Opus 5.5 \citep{anthropic2026opus55} and Claude Fable 5.2 \citep{anthropic2026fable52} ran at provider defaults with a $16{,}000$-token cap, compared against same-day Grammar-RAG-v3 NoRAG runs (Appendix~\ref{app:rag}), GPT-6.2 Astra NoRAG and an $\$8$ NoRAG run of Claude Opus 5.5 (Claude Fable 5.2 had no NoRAG run, and GPT-6.2 Astra and Claude Opus 5.5 each left one cell blank).

\begin{table*}[t]
\centering\small
\begin{adjustbox}{max width=\textwidth}
\begin{tabular}{lrrrrrrlrrr}
\toprule
 & \multicolumn{4}{c}{Whole grammar in context} & \multicolumn{2}{c}{Same model} & & \multicolumn{2}{c}{Checks (\%)} & \\
\cmidrule(lr){2-5}\cmidrule(lr){6-7}\cmidrule(lr){9-10}
Run & Apurin\~a & Chukchi & Welsh & Pooled & None & Three & Grammar $-$ none [95\% CI] & Quote found & Absence right & Cost (\$) \\
\midrule
GPT-5.4 & 86.5 & 83.1 & 80.3 & \textbf{83.2} & 74.6 & 79.2 & $+$8.6 [$+$4.2, $+$13.0] & 93 (376) & 95 (147) & 87 \\
GPT-5.4 (value first) & 85.2 & 82.6 & 79.8 & \textbf{82.4} & -- & -- & -- & 95 (384) & 96 (139) & 85 \\
GPT-5.4-nano$^a$ & 79.4 & 81.5 & 76.9 & \textbf{79.3} & 64.6 & 71.5 & $+$14.7 [$+$9.8, $+$19.7] & 99 (343) & 87 (177) & 3 \\
GPT-6.2 Astra & 82.5 & 81.5 & 79.2 & \textbf{81.0} & 80.5 & 81.8 & $+$0.6 [$-$2.7, $+$3.8] & 99 (457) & 98 (65) & 222$^b$ \\
Grok-4 (reasoning)$^a$ & 85.2 & 82.6 & 82.1 & \textbf{83.2} & 69.8 & 79.1 & $+$13.4 [$+$9.2, $+$17.8] & 86 (308) & 93 (222) & 56$^b$ \\
Claude Opus 5.5 & 84.5 & 82.6 & 78.5 & \textbf{81.8} & 79.9 & -- & $+$1.9 [$-$1.0, $+$4.8] & 98 (451) & 99 (87) & 68 \\
Claude Fable 5.2 & 85.8 & 85.1 & 81.5 & \textbf{84.1} & -- & -- & -- & 98 (449) & 99 (74) & 87 \\
\midrule
Related languages & 75.5 & 68.7 & 80.3 & 74.6 & -- & -- & -- & -- & -- & -- \\
\bottomrule
\end{tabular}
\end{adjustbox}
\caption{Whole grammars in context: Grambank accuracy (\%) on the $523$ coded cells of three languages ($155$, $195$ and $173$). \emph{None}: the same model without context. \emph{Three}: with three passages from the rebuilt grammar condition (Appendix~\ref{app:rag}). Intervals resample cells within language. \emph{Quote found}: share of the quotes given (their number in brackets) whose word sequences stand in the grammar. \emph{Absence right}: accuracy of the answers that rest on the grammar's silence (their number in brackets). Cost at list prices for the whole run. $^a$Grammars shortened to fit the model's input limit. $^b$Some prices not published by the host, estimated.}
\label{tab:wholebook}
\end{table*}

\paragraph{Results.} Full grammars close parametric model gaps (Table~\ref{tab:wholebook}). Specifically, the obtained results provide evidence that can reveal how strongly book access helps weaker models: the two GPT-5.4 field orders agree on $89.5\%$ of cells ($0.8$-point pooled difference), gains over related languages run from $+4.8$ points ($0.4$ to $9.0$, GPT-5.4-nano) to $+9.6$ ($5.0$ to $14.1$, Claude Fable 5.2), and the NoRAG lead of GPT-6.2 Astra and Claude Opus 5.5 over GPT-5.4 ($+5.9$ and $+5.4$ points) disappears once the grammar is in context ($-2.1$ and $-1.3$, where both intervals include zero). With identical grammars, Claude Fable 5.2 edges out Claude Opus 5.5 by $+2.3$ points ($0.8$ to $4.0$), and GPT-5.4-nano trails whole-grammar GPT-5.4 by $3.8$ points ($-7.5$ to $-0.4$) while beating no-context GPT-5.4 by $+4.7$. Predictions grounded in grammatical silence are right in $87\%$ (GPT-5.4-nano) to $99\%$ (both Claude models) of cases, and a quote is counted as verified whenever at least $60\%$ of its four-grams appear in the source text after splitting on ellipses.

\paragraph{Consensus disagreements with Grambank.} Across $21$ cells ($7$ Apurin\~a, $8$ Chukchi and $6$ Welsh) all seven whole-grammar runs output the exact same non-gold value, while a majority of runs disagrees with Grambank on $84$ cells. Assessing the coding quality of a reference database poses numerous challenges, one of which is the quality and consistency of rule application across chapters: one author audited all $21$ unanimous cells plus four split cells against the source grammars and official Grambank coding rules, and judged Grambank wrong on $15$ of the $21$ ($5$ Apurin\~a, $6$ Chukchi and $4$ Welsh), the models wrong on $1$ (Apurin\~a GB146), and $5$ undecidable from the grammar alone (and on the four split cells, Grambank wrong on three and the model majority on one). Identified gold errors cover misapplied coding rules (e.g.\ GB323, GB314, GB315, GB408), a legacy value carried over from an older Grambank questionnaire (Apurin\~a GB433), and Welsh entries contradicted by the 2015 edition of the coder's grammar (e.g.\ GB309, GB321). One unblinded author conducted this audit, so we treat it as exploratory and still score all $21$ cells as model errors in Table~\ref{tab:wholebook}, whereas a full resolution could be done by another round of annotations, perhaps helped by independent specialist review.

\section{Models and Compute}
\label{app:models}

In this section we describe our experiments and the models used for all primary typological runs alongside their retrieval and compute set up. One can attempt a rough categorization of these systems into: a) five open-weight checkpoints with published parameter counts in Table~\ref{tab:modelsizes}, where we report both total and active per-token parameters on the three mixture-of-experts architectures, and b) five proprietary API models whose parameter counts have not been disclosed.

\paragraph{Decoding and retrieval settings.}
Every primary prediction comes from one zero-shot call with no in-context examples at temperature $0.1$ and provider defaults otherwise, capped at $200$ output tokens with no training, fine-tuning or hyperparameter search. Our two grammar setups differ in corpus construction and passage ranking, and it is important to consider the factors that might contribute to the different retrieval quality between them. Original Grammar-RAG scores $300$-word chunks with a $50$-word overlap under default Okapi BM25 in \texttt{rank\_bm25}, sends the top three chunks cut at $3{,}000$ characters, and queries April 2026 live English Wikipedia through \texttt{wikipedia-api} whenever DReaM holds under $500$ words for a language. Grammar-RAG-v3 instead cuts grammars into $150$-word chunks with a $40$-word overlap and keeps only chunks that pass our text filter, omit WALS, World Atlas, Grambank, Dryer and Haspelmath, have at least a $0.10$ function-word ratio in the grammar's language, and match a BM25 keyword. Those candidates are ranked by cosine similarity to the feature summary under \texttt{multilingual-e5-base}, and the top three chunks are sent up to $3{,}000$ characters. Throughout the study, treebanks come from UD release $2.14$, models are queried via \texttt{openai} and in Appendix~\ref{app:wholebook} also \texttt{anthropic}, Appendix~\ref{app:dependence} uses \texttt{numpy} and \texttt{scipy}, and our code lists all packages without pinned run-time versions.

\paragraph{Compute and infrastructure.}
All primary predictions were collected via hosted Microsoft Azure and Azure AI Foundry endpoints under the names in Table~\ref{tab:modelsizes}, without model training, local GPU compute, or logged provider build stamps. In the main paper, we present a series of experiments where the datasets used for evaluation span $40$ runs on Grambank-75 across ten models and four conditions ($12{,}855$ cells per run), $30$ runs on WALS-75 across NoRAG, Stats-RAG and Sent-RAG ($4{,}477$ cells per run, while seven unsaved-passage Grammar-RAG runs are omitted), and $10$ runs on WALS-998 ($59{,}887$ cells per run). Invalid outputs are dropped, so the logs of these $80$ runs store roughly $1.24$ million scored predictions rather than raw API request counts. Four spring Grambank-75 runs had incomplete logs, namely GPT-5.4-nano under Sent-RAG and Grammar-RAG and DeepSeek-V3.2 and Llama-3.3-70B under Stats-RAG. We repeated all four in full in October 2026 and use those October runs throughout, so GPT-5.4-nano's paired Grammar-RAG delta in Table~\ref{tab:paired} compares October against spring NoRAG. In light of these compute demands, approaches that achieve good performance with fewer resources should be prioritized: in November 2026 we added $52$ targeted runs outside the pooled scores ($20$ Grammar-RAG-v3 runs, $20$ same-day NoRAG runs on the $17$ and $9$ grammar languages, and $12$ robustness runs in Appendix~\ref{app:robust}, about $141{,}000$ predictions) plus five GPT-6.2 Astra runs ($81{,}236$ predictions, Appendix~\ref{app:astra}).

\begin{table}[t]
\centering\small
\setlength{\tabcolsep}{4pt}
\begin{adjustbox}{max width=\columnwidth}
\begin{tabular}{@{}l l r@{}}
\toprule
Model & Access & Parameters \\
\midrule
GPT-5.4                  & API   & not disclosed \\
GPT-5.4-nano             & API   & not disclosed \\
GPT-4o                   & API   & not disclosed \\
Grok-4 (reasoning)       & API   & not disclosed \\
Grok-4 (non-reas.)       & API   & not disclosed \\
\midrule
DeepSeek-V4-Pro          & open  & $1.6$T / $49$B active \\
DeepSeek-V3.2            & open  & $685$B / $37$B active \\
Mistral-Large-3.2        & open  & $675$B / $41$B active \\
Llama-3.3-70B-Instruct   & open  & $70$B \\
Phi-4                    & open  & $14$B \\
\bottomrule
\end{tabular}
\end{adjustbox}
\caption{The ten evaluated models. \emph{Access} distinguishes models served
only through a vendor API from those with published weights. For the three
mixture-of-experts models the second figure is the number of parameters active
per token. The remaining open-weight models are dense.}
\label{tab:modelsizes}
\end{table}

\clearpage
\section{Licences and Attribution}
\label{app:licences}

\paragraph{Redistributed in our release.}
Our release will redistribute two CC~BY~4.0 reference databases: a) \textbf{WALS} \citep{dryer2013wals} in its four unmodified CLDF core tables ($76{,}475$ values across $3{,}573$ languages, $192$ parameters and $1{,}143$ codes), and b) \textbf{Grambank} \citep{skirgard2023grambank} \emph{with one declared modification} as required under CC~BY~4.0, namely pivoting its canonical long table into a wide matrix of $2{,}467$ languages by $195$ feature columns with no coded value altered or added or deleted, accompanied by full attribution.

\paragraph{Used but not redistributed.}
Universal Dependencies \citep{demarneffe2021ud,ud214} carries per-treebank licences (chiefly CC~BY-SA~4.0, with a subset under CC~BY-NC-SA~4.0), while the DReaM grammar collection \citep{virk2020dream} and English Wikipedia \citep{wikipedia2026} (CC~BY-SA~4.0) were queried solely at inference time. None of those treebank, grammar or encyclopaedia texts will be included in our release, so no share-alike or non-commercial clause carries over to it.

\paragraph{Released by us and intended use.}
In our release, we will make our code and data available in order to promote open checks on every feature score: a) model predictions, per-feature trust maps and derived validation splits will carry CC~BY~4.0, and b) all analysis and plotting scripts will carry the MIT licence. As regards intended use, these artefacts can be used to assess the extent to which human coders can rely on model outputs per feature in research evaluation, rather than serve as a deployable annotation system.

\end{document}